\PassOptionsToPackage{protrusion=false}{microtype}
\PassOptionsToPackage{nobottomtitles*}{titlesec}
\AddToHook{package/hyperref/before}{\RequirePackage{titlesec}}
\documentclass{jingdong}

\usepackage{amsmath,amssymb,graphicx,booktabs}
\usepackage{xcolor,colortbl,url,placeins}
\usepackage{array,fix-cm}
\definecolor{ink}{RGB}{28,49,63}
\definecolor{petrol}{RGB}{8,101,97}
\newcommand{\lead}[1]{{\bfseries #1}}
\newcommand{\method}{LiveHuman-Omni}
\newcommand{\sg}{\operatorname{sg}}
\newcommand{\video}{\mathrm{v}}
\newcommand{\audio}{\mathrm{a}}
\newcommand{\tabsetup}{\centering\small\renewcommand{\arraystretch}{1.12}\setlength{\tabcolsep}{4.5pt}}
\newcommand{\header}[1]{{\bfseries #1}}

\hypersetup{pdftitle={LiveHuman-Omni: Towards Unified Control of Human Appearance, Motion and Voice in Audiovisual Generation},pdfauthor={Tengjie Li, Tao Liu, Xiyang Li, Rong Qin, Ke Lin, Shikui Tu, Youzheng Wu, Xiaodong He},pdfsubject={Controllable audiovisual generation}}
\makeatletter
\def\fps@figure{t}
\def\fps@table{t}
\makeatother
\setcitestyle{square}

\graphicspath{{figures/}}

\title{LiveHuman-Omni: Towards Unified Control of\\Human Appearance, Motion and Voice in Audiovisual Generation}
\newcommand{\bylineentry}[2]{\mbox{#1$^{#2}$}}
\newcommand{\authorcontact}[2]{\mbox{#1\enspace\href{mailto:#2}{\color{black}\texttt{#2}}}}
\renewcommand{\authorlist}{\bylineentry{Tengjie Li}{2,1,*} & \bylineentry{Tao Liu}{1,*} & \bylineentry{Xiyang Li}{1,*} & \bylineentry{Rong Qin}{1,3} \\[1pt]
\bylineentry{Ke Lin}{1,\dagger} & \bylineentry{Shikui Tu}{2} & \bylineentry{Youzheng Wu}{1} & \bylineentry{Xiaodong He}{1}}
\renewcommand{\affiliationlist}{$^1$\,JD Technology\qquad $^2$\,Shanghai Jiao Tong University\qquad $^3$\,Nankai University}
\newcommand{\authorroles}{$^{*}$\,Equal contribution\qquad $^{\dagger}$\,Project Leader and Corresponding Author}
\newcommand{\authoremails}{\authorcontact{Tengjie Li}{765127364@sjtu.edu.cn}\qquad \authorcontact{Ke Lin}{linke.jason@jd.com}}

\abstract{Human video generation often requires combining appearance, motion and voice from different sources. Yet a single reference can convey several attributes that require independent control. For example, a model may copy the performer's face from a video meant to guide motion alone, even when a portrait specifies the target identity. To enable selective control, we present LiveHuman-Omni, a unified audiovisual model with 56 input configurations in seven task families. Our Omni data pipeline pairs real target clips with references that decouple identity from motion and timbre from spoken content. Prompts specify how each reference applies to a character or the scene. Built on MiniMax H3, LiveHuman-Omni learns these combinations through multi-task supervision and refinement on high-quality clips. However, the model may still assign one character's face or voice to another despite the high audiovisual quality of the generated video. We address this via reinforcement learning (RL), rewarding identity preservation, voice matching and adherence to scripted speaking turns for each character. We also cap video preference weights for clips with confirmed identity or speaker errors, even when they score above the group mean. During RL, visual quality and identity preservation do not always improve together. We therefore use adaptive on-policy distillation to learn from an identity teacher and a quality teacher. In motion transfer, the preferred teacher can vary with initial noise, so we compare previews to select one for early video denoising. On HumanCtrl-Bench, LiveHuman-Omni ranks second among six models, four of them closed-source, with a mean generation rank of 3.00 versus 4.75 for H3. Under joint appearance, motion and voice control, target face similarity rises from 0.336 to 0.636 while mean timbre similarity remains at 0.577. \mbox{The project page is at \url{https://tjielee.github.io/LiveHuman-Omni/}.}}

\DeclareCaptionFont{teasersize}{\fontsize{8.6}{9.9}\selectfont}
\renewcommand{\maketitle}{\begingroup
  \setlength{\parskip}{0pt}
  \centering
  \jingdongred{\hrule height 0.5pt}
  \vspace{1.85mm}
  \renewcommand{\titlefont}{\fontsize{14.3}{17}\selectfont}
  \titlelist\par
  \vspace{1.4mm}
  \jingdongred{\hrule height 0.5pt}
  \vspace{2mm}
  {\sffamily\fontsize{11.2}{13.0}\selectfont
   \setlength{\tabcolsep}{11pt}
   \begin{tabular}{@{}cccc@{}}
   \authorlist
   \end{tabular}\par}
  \vspace{3pt}
  {\affiliationfont \jdmedium \affiliationlist\par}
  \vspace{2mm}
  \endgroup
  \begin{tcolorbox}[enhanced,colback=white,colframe=jingdongbg,
    boxrule=0.5pt,arc=2mm,left=2.6mm,right=2.6mm,top=1mm,bottom=1mm,
    before skip=0pt,after skip=2.5mm]
  \setlength{\parskip}{0pt}
  \setlength{\parindent}{0pt}
  {\abstractfont\sffamily\bfseries\jingdongred{Abstract}\par}
  \vspace{1mm}
  \renewcommand{\abstractinfont}{\fontsize{9.4}{10.45}\selectfont}
  {\abstractinfont\abstractlist\par}
  \checkdatalist
  \end{tcolorbox}
  \thispagestyle{firststyle}
}

\makeatletter
\newcommand{\firstpagenote}[1]{\begingroup
  \renewcommand{\thefootnote}{}
  \renewcommand{\@makefntext}[1]{\noindent ##1}
  \footnotetext{\fontsize{8.5}{10.2}\selectfont #1}
  \endgroup}
\makeatother
\begin{document}
\vspace*{-30pt}
\maketitle
\firstpagenote{\authorroles\par\authoremails}
\begingroup
\setlength{\intextsep}{7pt}
\begin{figure}[!tp]
\centering
\includegraphics[width=0.976\linewidth]{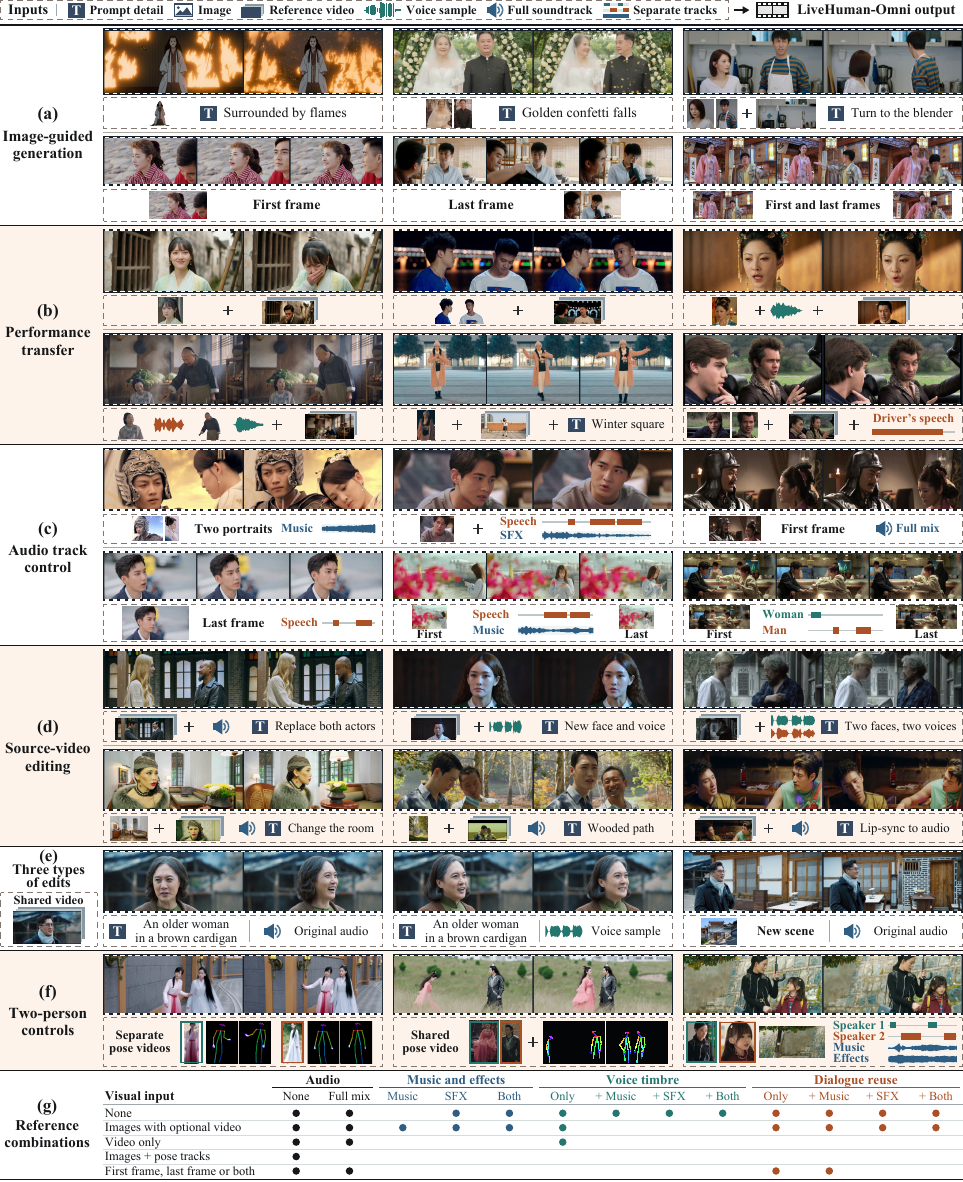}
\captionsetup{font=teasersize,skip=3.6pt}
\caption{\lead{Reference combinations in LiveHuman-Omni.} All examples use text prompts, with \textbf{T} highlighting selected details. Dashed boxes mark inputs and filmstrips show outputs. (a)~Image-guided generation can combine portraits of multiple people with a scene reference or use the first frame, last frame or both. (b)~Reference videos guide performance transfer. (c)~Images or keyframes accompany audio tracks. (d)~Edits change characters, scenes or lip movements. (e)~Two edits of the same video replace the character, one retaining the original audio and the other using a new voice. A third changes only the scene. (f)~Two characters follow separate pose sequences, a shared pose sequence or distinct dialogue tracks. (g)~Dots mark supported combinations. \lq\lq Both\rq\rq{} denotes music and sound effects.}
\label{fig:teaser}
\end{figure}
\endgroup

\clubpenalties 3 10000 10000 0\relax
\widowpenalty=10000
\setlength{\parskip}{5pt plus 1pt}
\section{Introduction}
\label{sec:intro}

\begingroup
\linespread{0.928}\selectfont
Digital humans are widely used in e-commerce~\citep{dreamactor,dualcast} and entertainment~\citep{jali,dramadir}, where creators often need to vary a character's actions and dialogue while preserving the character's appearance and voice. When these attributes come from different sources, creators need fine-grained control over which aspects of each reference the model should reproduce. Depending on the prompt, a reference image can specify a character's appearance or fix the composition of the first or last frame~(Figure~\ref{fig:teaser}a). Likewise, for a single speaker, creators can retain the original soundtrack or have the same dialogue spoken in a voice specified by a separate sample~\citep{omnicustom}~(Figure~\ref{fig:teaser}e). With two speakers, however, a model may reproduce both voices faithfully yet assign them to the wrong characters. Controllable generation in multi-person scenes thus requires the model to infer from the prompt both what each reference controls and which character should speak in a given voice~\citep{multitalk,anytalker} or perform a given action~\citep{dancetogether,motiontwin}.

Although commercial systems have made substantial progress in multi-person video generation~\citep{groupref} and multi-reference audiovisual generation~\citep{orav,humanctrl}, following these reference assignments remains challenging for leading open-weight models such as MiniMax H3~\citep{h3}. The difficulty is particularly pronounced when references provide conflicting cues about the same attribute. A video supplied solely to guide motion, for example, introduces repeated views of the performer's face into the visual context, even when a separate portrait specifies the target identity. H3 may consequently reproduce the performer's face along with the desired action. In this case, a closer match to the reference video makes the output less faithful to the prompt. To address such conflicts across diverse reference combinations, we introduce \mbox{\method{}}, a unified audiovisual generation model built on H3 that supports 56 input configurations across seven task families. Our Omni data pipeline provides diverse combinations of references and prompts for multi-task supervised fine-tuning and quality training, enabling the model to learn which attributes to transfer from each reference. To address persistent mismatches in complex multi-person scenes, we apply reinforcement learning (RL) with per-character rewards. During RL, however, improvements in identity preservation do not always coincide with gains in audiovisual quality. To retain both strengths in a single model, we use adaptive on-policy distillation (OPD) to combine two complementary policies from the same training run.

\begingroup\spaceskip=.32em plus .15em minus .115em\looseness=-1
A central challenge in constructing training data for Omni generation is that real audiovisual clips naturally couple attributes that users need to control independently. Training examples must therefore provide supervision for transferring a performer's movements to a different character or reproducing a speaker's timbre with different words. Prior work has explored matching people across shots~\citep{muss}, pairing performers with similar movements~\citep{motiontwin} and associating faces with voices across clips~\citep{presence} to provide supervision for individual controls. Building on these approaches, our Omni data pipeline pairs real video clips and their original soundtracks with task-specific combinations of references. To decouple identity from motion, we pair portraits from other shots with pose sequences or synthetic videos of different performers reproducing the original actions. For speech, we distinguish between voice control and dialogue reuse. A script and a voice sample specify the spoken content and timbre separately, whereas a dialogue track preserves the original speech, including its timing and pauses. In either case, music and sound effects can be reused independently by supplying the corresponding tracks. For each reference combination, we adapt a shared scene description into a prompt that specifies which attributes each reference controls and whether it applies to a particular character or to the scene as a whole.
\par\endgroup

Learning to follow these prompts across diverse reference combinations requires balancing task coverage with the quality of the training data. Since stringent quality filtering can leave some combinations underrepresented, we first adapt H3 to the full task mixture via multi-task supervised fine-tuning (SFT) with inverse classifier-free guidance~\citep{diffsynth}. During quality training (QT), we further refine the model on clips selected for visual clarity, audiovisual synchrony and scene diversity.

Following multi-task SFT and QT, we employ reinforcement learning~\citep{omnift} to improve instruction adherence in complex multi-person scenes. Given the same prompt and references, two generated videos may exhibit comparable audiovisual quality yet differ in how faithfully they reproduce each character's appearance and voice. To capture distinctions that overall quality scores can overlook, we formulate an audiovisual \mbox{preference} optimization objective with per-character rewards. These rewards assess each character's similarity to the assigned portrait and voice, as well as the consistency of their speaking activity with the specified dialogue turns. In motion transfer, we condition positive quality rewards on successful identity verification so that visual quality cannot offset identity penalties. Since preference weights depend on each candidate's reward relative to the mean for the same inputs, a video with identity or speaker errors may still receive a positive preference when other candidates score lower. We therefore cap the normalized video preference weights of candidates with confirmed errors to avoid reinforcing identity and speaker \mbox{assignment errors during training.}

During RL, we identify two complementary policies from the same training run and use them as an identity teacher and a quality teacher. Although the identity teacher matches more target characters overall, only the quality teacher preserves every character's identity on some motion-transfer trajectories. Even with the same prompt and references, changing the initial noise can reverse the teachers' ranking in visual quality. Our adaptive OPD approach therefore selects a teacher for each motion-transfer trajectory. We compare previews generated by both teachers using the same prompt, references and initial noise as the student. We apply the per-character identity checks from preference optimization to select a teacher, favoring the higher-quality preview when both pass with similar identity scores. Since the student's trajectory may diverge from the previews, we restrict adaptive teacher selection to early video denoising. The quality teacher supervises later video steps, all audio and all other tasks. At inference, the student generates video and audio jointly without either teacher.

\begin{samepage}
Our contributions are threefold.
\begin{itemize}
\setlength{\itemsep}{7pt}\setlength{\parsep}{2pt}
\item From real audiovisual clips, our Omni data pipeline constructs supervision for 56 input configurations across seven task families. It separates identity from motion and timbre from spoken content, then specifies how the references apply to each character or to the scene as a whole.
\item We design a post-training strategy for controllable human video generation that combines per-character audiovisual rewards with adaptive OPD. We optimize reference adherence for each character through reinforcement learning and consolidate the resulting policies into a single model by dynamically selecting a teacher for each motion-transfer trajectory based on identity preservation and visual quality.
\item Across the four generation tasks of HumanCtrl-Bench~\citep{humanctrl}, \method{} improves on H3 in overall task fulfillment and is competitive with closed-source models. Under joint control of appearance, motion and voice, it raises target face similarity from 0.336 to 0.636 while matching H3 in mean timbre similarity and surpassing all four closed-source baselines in endpoint pose accuracy.
\end{itemize}
\end{samepage}
\endgroup
\section{Related Work}
\label{sec:related}

\lead{Multi-reference audiovisual generation.}
Joint audiovisual models such as Ovi~\citep{ovi} and LTX-2~\citep{ltx2} learn to synchronize sound with visible events. This correspondence can also guide generation, with speech driving facial and body motion~\citep{humo,omnihuman15} and sound effects cueing events on screen~\citep{mtv}. In dialogue, however, accurate lip synchronization alone cannot establish whether the intended character is speaking~\citep{whosays}. Multi-person animation methods address this ambiguity by linking each speech track to a specific character~\citep{multitalk,anytalker}. When a script supplies the words and audio samples specify timbre~\citep{idlora,omnicustom}, the model must associate each face with the intended voice~\citep{omnicustomizer,dreamidomni}. Motion transfer similarly requires matching each character to a performer in a driving video~\citep{motiontwin} or to a pose sequence~\citep{dancetogether}. For models that combine image, pose and audio references~\citep{mmcontrol}, recent benchmarks assess which attributes are transferred from each input and to which character~\citep{orav,humanctrl,multiref}. In adapting MiniMax H3, we explicitly assign references to characters in the training prompts and use the same assignments to define per-character rewards.

\lead{Data for compositional control.}
Matching the same subject across settings~\citep{phantomdata,opens2v} or shots~\citep{echoshot,muss} holds identity fixed as motion varies. Conversely, the MotionTwin dataset introduced in WeLike2Party~\citep{motiontwin} pairs different characters rendered with identical pose sequences and camera trajectories. For speech, Identity as Presence~\citep{presence} uses speaker diarization and lip synchrony to match voices to faces, while Omni-Customizer~\citep{omnicustomizer} synthesizes reference speech to separate timbre from spoken content. UniSwap~\citep{uniswap} and the reconstruction stage of AVE~\citep{ave} pair synthetic inputs with real audiovisual targets. Our Omni data pipeline keeps the original video and soundtrack as the target while assembling and verifying the visual and audio references required by the task. We adapt the scene description to specify what each reference controls for a character or the scene.

\lead{Audiovisual reinforcement learning.}
Audiovisual RL methods differ in how they assign credit across modalities. OmniNFT~\citep{omnift} extends DiffusionNFT~\citep{diffusionnft} by routing advantages to the relevant modality, while AV-GRPO~\citep{avgrpo} holds one modality fixed to optimize the other. Adaptive Reward Routing~\citep{arr} adjusts reward weights and scales updates across layers. In human video generation, the reward must also reflect whose identity each character should preserve. IPRO~\citep{ipro} compares generated faces with those in the ground-truth video, while Identity-GRPO~\citep{idgrpo} learns an identity reward from preferences over multi-person videos. In TAVR~\citep{tavr}, the reference video specifies the target identity, and facial similarity to the ground-truth video determines the preferred output. In portrait-guided motion transfer, however, matching the performer's face can indicate identity leakage. We therefore measure how much more closely each generated face resembles the assigned portrait than the corresponding performer.

\lead{On-policy distillation.}
In OPD, the student learns from teacher feedback on its own samples~\citep{gkd,i2vopd}. DexOPD~\citep{dexopd} augments supervision from task specialists by comparing the rewards of student samples generated from the same initial noise. When RL yields complementary policies, distillation also requires deciding which teacher should supervise each sample. Flow-OPD~\citep{flowopd} and AudioMixdown~\citep{mixdown} select specialists by task and audio domain, respectively, while DanceOPD~\citep{danceopd} selects a velocity field for the capability each sample requires. The source of supervision can also vary within a sample. TIDE~\citep{tide} gradually shifts emphasis from aesthetics to realism as denoising progresses, whereas OmniOPD~\citep{omniopd} assigns audio and video supervision to separate specialists. In motion transfer, the preferred teacher for early video denoising can vary with the initial noise even when the prompt and references are fixed. We therefore select a teacher for each trajectory using previews generated from the student's initial noise, giving priority to identity preservation for each character and using visual quality to resolve close matches.
\setlength{\parskip}{5pt plus 1pt}
\setlength{\textfloatsep}{9pt plus 1pt minus 2pt}
\linespread{1.045}\selectfont
\section{Multi-Reference Data Construction}
\label{sec:data}

\begin{figure}[t]
\captionsetup{skip=3pt}
\centering
\includegraphics[width=0.99\linewidth]{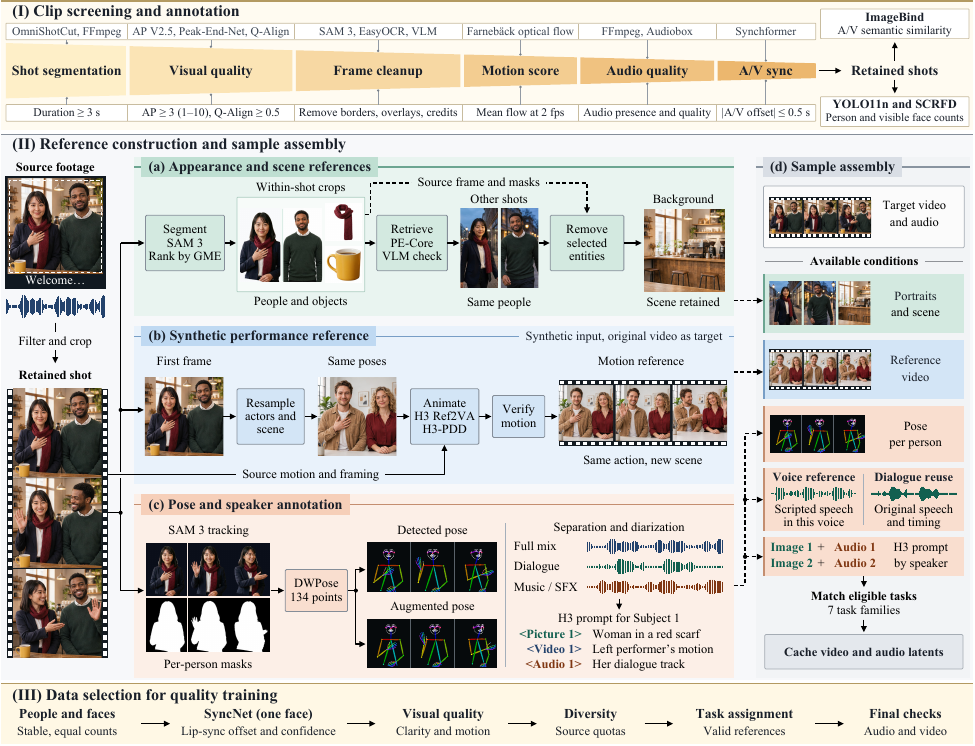}
\caption{\lead{Multi-reference data construction.} \lead{(I)} After screening, we assess audiovisual correspondence and count people and visible faces. AP denotes Aesthetic Predictor V2.5. \lead{(II)} Each sample~(d) pairs a target clip and its prompt with the images~(a), synthetic motion videos~(b), poses or audio tracks~(c) required by the task. The prompt in~(c) links references to a character. Voice samples specify timbre for scripted speech, while dialogue tracks preserve the original speech and timing. \lead{(III)} For quality training, we check lip synchrony with SyncNet in clips with one visible face, select diverse clips, assign tasks and validate samples. Frames and waveforms are illustrative.}
\label{fig:pipeline}
\end{figure}

A single audiovisual clip may meet the requirements of several generation tasks depending on which aspects of the scene can be specified through the available references. To accommodate the 56 input configurations across seven task families described in Appendix~\ref{app:mixture}, our Omni data pipeline constructs candidate image, motion and audio references for each real clip. The assigned task determines which of these references accompany the prompt, while the original video and full soundtrack serve as the supervision target. To specify how the selected references jointly define the target scene, we adapt a shared audiovisual description into a prompt that identifies each reference by index and indicates which attributes it controls for a character or the scene. Together, the prompt and ordered reference lists form the conditioning input $\mathcal{C}$, which reduces to the prompt alone for text-only generation. Figure~\ref{fig:pipeline} illustrates the overall pipeline, including how we select a subset of clips for audiovisual quality and visual diversity and assign each selected clip to a single eligible task.

\subsection{Shot Selection and Image References}

We use OmniShotCut~\citep{shotcut} to segment videos into shots and filter them by duration and visual quality. After removing credits and black borders, we retain the largest rectangular crop free of detected subtitles and overlays. We measure motion magnitude and audio quality and discard shots whose absolute audiovisual offset exceeds 0.5\,s. Appendix~\ref{app:data} details the screening criteria and thresholds.

\lead{People and objects.}
For each shot, a vision-language model~\citep{q38} describes the characters' hair, clothing and accessories as well as the objects they handle. We segment people and objects with Xiaomi-Lens-0~\citep{lens} and SAM~3~\citep{sam}, then rank candidate crops of each person or object by visual quality and GME~\citep{gme} similarity to the corresponding description. Each selected crop provides a foreground cutout for retrieval, a view with surrounding context for verification and a mask for background inpainting.

\lead{Cross-shot portraits.}
We retrieve portraits of the same person from other shots in the same series or season to avoid revealing the target pose and setting. Using Perception Encoder (\mbox{PE-Core})~\citep{pe}, we encode the foreground cutouts and rank candidates by cosine similarity to the target cutout. After excluding weak matches and near duplicates, we use a vision-language model to verify identity from the contextual crops. We favor portraits whose backgrounds differ from the target scene and omit the cross-shot portrait if no candidate qualifies.

\lead{Scenes and keyframes.}
We select a clear frame from the target shot as the scene reference. To avoid duplicating subjects across references, we use Fibo~2.0~\citep{fibo} to remove only people and objects with separate reference images. Keyframes constrain the entire composition at the beginning or end of the clip, so we retain the original first frame, last frame or both.

\subsection{Motion and Audio References}

\lead{Motion videos.}
To separate motion from identity, we synthesize motion references in which different performers reproduce the target actions. For same-scene transfer, we use video editing models to replace the foreground performers while preserving the action, background, lighting and camera motion. For cross-scene transfer, we redraw the first frame under pose guidance~\citep{controlnet}, varying appearance, clothing and setting while preserving the number of people, their relative positions, poses, gaze and interactions. After checking anatomy and spatial alignment, we animate the redrawn frame with models such as H3-PDD~\citep{h3pdd}, using the original video to guide the performance and camera motion. We use Qwen3.8-Flash-Next~\citep{flash} to compare the synthesized video with the target clip and verify that the new performers reproduce the original actions. We discard references with failed replacements, identity drift, anatomical errors or temporal discontinuities.

\lead{Pose sequences.}
We extract a pose sequence for each performer to control body motion and timing, as illustrated for one of the two performers in Figure~\ref{fig:pipeline}(IIc). We match each portrait to a masked RGB track from SAM~3~\citep{sam} and apply DWPose~\citep{dwpose} within expanded bounding boxes around each person. Adding a neck keypoint yields 134 keypoints per person per frame. To represent the same motion across body types, we augment a subset of pose sequences by varying limb lengths and body proportions while keeping the target video unchanged. The transformation stays fixed across frames to preserve temporal consistency.

In two-person scenes, the prompt links each portrait to a pose sequence to specify which performer's movements each character should follow. When the two sequences are rendered as separate videos, the prompt associates each portrait with a video by index. When both skeletons appear in a single video, the prompt distinguishes them by their positions on the left or right in the first frame. To capture details that skeletal motion alone may not fully convey, the prompt further specifies gaze, facial expressions and lip movements.

\lead{Voice and soundtrack references.}
We construct speech references in two ways, depending on whether the task requires preserving the original dialogue. For voice control, the prompt specifies what the character says and a speech sample provides the target timbre. To separate timbre from spoken content, we use a different utterance by the same speaker from another shot, although some examples use a short excerpt from the target clip. When a task requires the original dialogue and its timing, we use DBS-TIGER-DnR~\citep{dbs} to separate the original mix into dialogue, music and sound effects. The dialogue track serves as the speech reference, with annotations for speaker IDs, the start and end times of each utterance and any pauses. In either case, we can also include the music track, the sound effects track or both. For tasks that require the entire soundtrack, we supply the original mix directly. The full original mix remains the audio target regardless of which references are supplied.

\subsection{Clip Selection and Task Assignment}
\label{sec:selection}

\lead{Quality screening.}
Clips in the curated subset must meet the duration and resolution requirements in Table~\ref{tab:screening} of Appendix~\ref{app:data} and have at least one valid image reference. The numbers of people and visible faces must be equal, positive and constant across frames. Clips with a single visible face must also pass a SyncNet~\citep{syncnet} lip synchrony check. We score eligible clips on aesthetics, visual quality and motion, awarding one point for each of the six thresholds they meet. Among clips scoring at least three points, we select the highest-scoring clip from each episode. A vision-language model checks that faces are clearly visible in each selected clip before we admit it to the pool for diversity sampling.

\lead{Visual diversity.}
Because episodes of a series often share settings, selecting the best clip from each episode can still yield visually similar examples. For a fixed subset size, we reserve one clip per eligible series and distribute the rest in proportion to the square root of each series' candidate count. We cap each series at ten clips to limit overrepresentation.

We use farthest-point sampling~\citep{kcenter} to select visually diverse clips within these quotas. For clip $i$, we concatenate unit-length PE-Core features from frames at 10\%, 50\% and 90\% of its duration and $\ell_2$-normalize the result to obtain $f_i$. We process the series in a fixed order. To initialize the selected set $\mathcal{D}_{\mathrm{sel}}$, we choose the clip from the first series with the highest cosine similarity to that series' mean feature vector. For each subsequent series, we select one clip from a candidate set $\mathcal{U}$ restricted to that series. Once all series are represented, $\mathcal{U}$ includes all remaining clips from series below their allocated quotas. At each step after initialization, we add the candidate $i^*$ whose cosine distance $d_i$ to its nearest neighbor in $\mathcal{D}_{\mathrm{sel}}$ is largest.
\begin{equation}
 d_i=\min_{j\in\mathcal{D}_{\mathrm{sel}}}\bigl(1-f_i^\top f_j\bigr),
 \qquad i^*=\operatorname*{arg\,max}_{i\in\mathcal{U}} d_i .
 \label{eq:selection}
\end{equation}

\lead{Task assignment.}
To improve reference consistency in the curated subset, we update and deduplicate the selected clips' image references, rematch portraits across shots and verify clothing consistency before assigning tasks. We regenerate scene images to remove only those people and objects with separate references. The available references and framing determine task eligibility and assignment costs. For two-person pose control, for example, we require both portraits, exclude close-ups and assign a lower cost to wide shots. We set task counts separately for clips with one, two or at least three people. Within each group, minimum-cost matching assigns each clip to one eligible task while meeting these counts and minimizing total cost. We adjust assignments to reduce the concentration of any one series within a task without changing the task counts in each group or relaxing the reference requirements.

\subsection{Audiovisual Captioning and Prompt Assembly}
\label{sec:prompt-assembly}

\lead{Shared audiovisual captions.}
To keep dialogue, speaker attribution and event timing consistent across tasks, we construct a single base caption for each clip in the full dataset. MOSS~\citep{moss} transcribes the dialogue and records each utterance's speaker ID, start time and end time. We independently check the transcript against the audio with \mbox{Qwen3-ASR}~\citep{qwenasr}. MiMo-V2.6-Flash~\citep{mimo26} combines the video and transcript with descriptions of sound events and music from \mbox{Qwen3-Omni}~\citep{qwenomni} to produce a three-part caption. The first section interleaves actions and camera motion with verbatim dialogue in the original language and links each utterance to the corresponding character when the speaker is visible. The other two sections describe the soundscape and music separately. Since speaking order need not match portrait order, we index speakers and visible characters separately. In Figure~\ref{fig:prompt-voices} of Appendix~\ref{app:assembled-prompts}, for example, the first speaker (S1) is the woman in \mbox{\texttt{<Picture 2>}}.

\lead{H3 prompt assembly.}
While the base caption describes the target scene, the task determines which attributes to draw from each reference. Text-only generation uses the caption directly, and keyframe control can reuse it with an instruction identifying the first frame, last frame or both. For motion transfer, the prompt can assign different movements from a shared video to two characters while specifying their appearances independently. In Figure~\ref{fig:pipeline}(IIc), for example, the prompt directs the woman in the red scarf to follow the movements of the performer on the left in \mbox{\texttt{<Video 1>}}. Her appearance comes from \mbox{\texttt{<Picture 1>}} and her dialogue and its timing from \mbox{\texttt{<Audio 1>}}. If a motion-transfer task provides no portrait, the prompt describes the target appearance explicitly.

To encode these assignments, Qwen3.8-Flash-Next~\citep{flash} rewrites the base caption in one pass using the task instructions and indexed references. The first three sections of the full MiniMax H3~\citep{h3} prompt define the reference assignments, summarize the task and specify what to preserve or transfer. The remaining three retain the event timeline, soundscape and music from the base caption. When the task calls for audio reuse, we incorporate annotations for the original mix or selected tracks without changing character or speaker IDs.

Before caching video and audio latents, we verify the media files and check reference indices, dialogue attribution and timing in the assembled prompt against the original annotations, discarding examples with ambiguous assignments. Appendix~\ref{app:assembled-prompts} provides complete prompts for keyframes, pose control, voice conditioning and dialogue reuse.
\begingroup
\linespread{1}\selectfont
\setlength{\parskip}{4pt plus 1pt}
\setlength{\abovedisplayskip}{6pt plus 1pt}
\setlength{\belowdisplayskip}{6pt plus 1pt}
\setlength{\abovedisplayshortskip}{3pt}
\setlength{\belowdisplayshortskip}{4pt}
\begin{figure}[t]
\captionsetup{skip=3pt}
\centering
\includegraphics[width=0.98\linewidth]{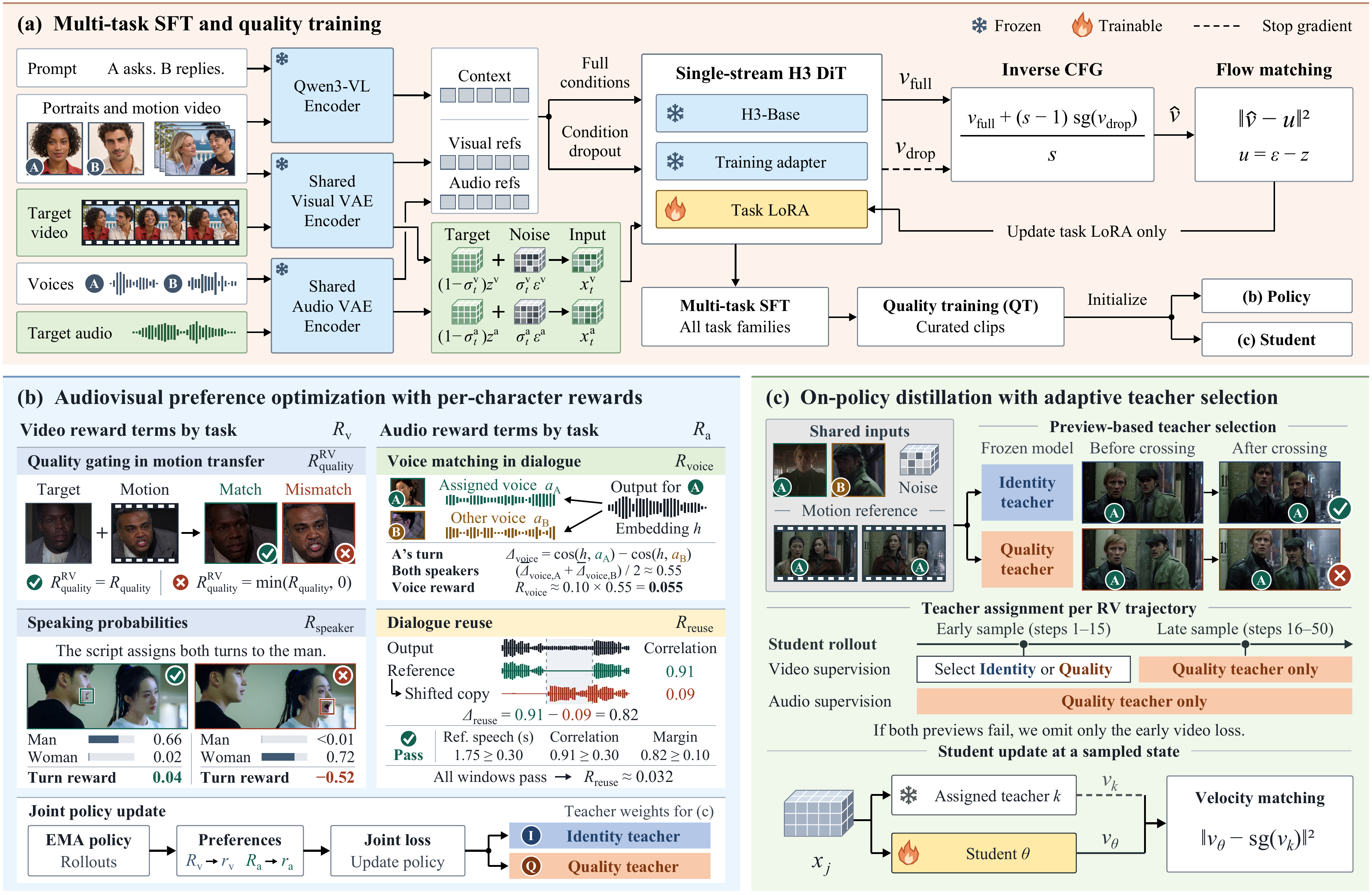}
\caption{\lead{Training LiveHuman-Omni.} \lead{(a) Supervised training.} Multi-task SFT and quality training update only the task LoRA via flow matching with inverse CFG. \lead{(b) Per-character rewards.} In video-guided motion transfer, a failed identity check caps the quality reward at zero. When the assigned speaker is visible, four weighted terms reward that speaker's activity and penalize listener activity. We compare each utterance with both samples, using green as the target for A and brown for B. Scaling the mean margin across speakers by 0.10 gives $R_{\mathrm{voice}}\approx0.055$. Dialogue reuse earns one bonus if every window meets all three thresholds. Here a shifted copy is the strongest alternative. \lead{(c)~Adaptive teacher selection in OPD.} Only the identity teacher preserves A's identity after the crossing, so it supervises early video denoising. The quality teacher supervises later video steps and all audio steps.}
\label{fig:method}
\end{figure}

\section{Methodology}
\label{sec:training}

\subsection{Multi-Task Supervised Fine-Tuning with Inverse CFG}
\label{sec:mid}

\begingroup\interlinepenalty=10000
We adapt MiniMax-H3 Base Ref2VA~\citep{h3}, denoted H3-Base, to use each reference as specified by the prompts constructed in Section~\ref{sec:data}. To preserve performance on simpler tasks, we retain text-only and single-reference examples alongside multi-reference examples throughout SFT.

For each input $\mathcal{C}$, Qwen3-VL~\citep{qwen3vl} encodes the prompt, reference images and sampled video frames. The visual and audio variational autoencoders (VAEs) each encode both references and targets in their modality. Only target latents receive noise, while clean reference latents and Qwen3-VL embeddings condition the single-stream diffusion transformer~\citep{dit} (Figure~\ref{fig:method}a).\par\endgroup

\lead{Joint audiovisual flow matching.}
Given these conditions and the noisy target latents, the transformer jointly predicts the video and audio velocities. For $m\in\{\video,\audio\}$, let $z^m$ denote the clean target latent and $\epsilon^m$ standard Gaussian noise. The modalities share a step index $t$ but use distinct noise levels $\sigma_t^m$. The noisy state and flow matching target~\citep{flowmatching} are
\[
 x_t^m=(1-\sigma_t^m)z^m+\sigma_t^m\epsilon^m,
 \qquad u^m=\epsilon^m-z^m.
\]

\lead{Training adapter and task LoRA.}
H3-Base has been distilled to produce predictions with classifier-free guidance (CFG)~\citep{cfg} in a single forward pass. The flow matching target $u^m$ contains no guidance term, so a task LoRA trained directly on $u^m$ could learn to counteract this guidance. To address this mismatch before learning new controls, we follow DiffSynth-Studio~\citep{trainingadapter} and introduce a removable training adapter. With H3-Base frozen, we train only the adapter by matching the model's prediction at $x_t^m$ to $u^m$. This step uses about 10,000 H3-Base clips generated with our references or drawn from the MiniMax-H3 Self-Generated Dataset~\citep{h3self}.

\begingroup\interlinepenalty=10000
During multi-task SFT and QT, the fitted adapter, encoders and backbone remain frozen. We update only the factors $A$ and $B$ of a task LoRA~\citep{lora} shared across tasks. For each adapted projection $W_0$, removing the training adapter at inference leaves only the task update $BA$.
\[
 W_{\rm train}=\underbrace{W_0+\Delta W_{\rm TA}}_{\text{frozen}}+\underbrace{BA}_{\text{task LoRA}},\qquad W_{\rm infer}=W_0+BA.
\]
\par\endgroup

\lead{Inverse classifier-free guidance.}
Although the adapter weights $\Delta W_{\rm TA}$ remain fixed, updates to $BA$ can change how the model responds to the prompt and references. To preserve guidance during these updates, we apply inverse CFG~\citep{diffsynth} to the current model's predictions for each example. At the same noisy state, we use $W_{\rm train}$ from Eq.~\eqref{eq:adapters} to predict $v_{\mathrm{full}}^m$ under the full conditions $\mathcal{C}$ and $v_{\mathrm{drop}}^m$ after condition dropout. The two predictions yield the following estimate of the unguided velocity and the corresponding flow matching loss
\begin{equation}
 \widehat v^m=\frac{v_{\mathrm{full}}^m+(s-1)\sg(v_{\mathrm{drop}}^m)}{s},\qquad
 \mathcal L_{\rm adapt}=\sum_m \lambda_m w_m(t)
 \left\|\widehat v^m-u^m\right\|^2_{M_m}.
 \label{eq:inverse}
\end{equation}
We set $s=3$ and use $\sg$ to stop gradients through the dropout branch. Matching $\widehat v^m$ to $u^m$ therefore gives the full branch the guided regression target $s u^m-(s-1)\sg(v_{\mathrm{drop}}^m)$. The modality weights $\lambda_m$ and timestep weights $w_m(t)$ scale the mean squared error over valid elements indicated by $M_m$. The dropout branch removes all conditions in 40\% of examples, removes only the prompt text in 40\% and retains only Qwen3-VL visual context in 20\%.

\subsection{Quality Training}
\label{sec:qt}

The selection criteria in Section~\ref{sec:selection} favor visual clarity, audiovisual synchrony and scene diversity, but training exclusively on the selected clips could leave some reference combinations underrepresented. We therefore learn joint control on the full task mixture during SFT before refining the same task LoRA on this subset. During QT, we keep the training adapter frozen and retain the inverse CFG objective, increasing $\lambda_{\audio}$ from 1 to 1.5 while keeping $\lambda_{\video}=1$. After removing the training adapter, we use the resulting QT weights to initialize both the policy for audiovisual preference optimization and the student for on-policy distillation.

\setlength{\parskip}{3pt plus 1pt}
\setlength{\abovedisplayskip}{4pt plus 1pt}
\setlength{\belowdisplayskip}{4pt plus 1pt}
\setlength{\abovedisplayshortskip}{3pt}
\setlength{\belowdisplayshortskip}{3pt}
\linespread{0.96}\selectfont
\subsection{Audiovisual Preference Optimization with Per-Character Rewards}
\label{sec:rl}

Even when the QT model reproduces the script with accurate lip synchronization, it may copy the performer's face from the motion video or assign an utterance to the wrong character. Standard rewards for audiovisual quality, synchronization, audio-text alignment and script accuracy can miss both errors (Appendix~\ref{app:reward}). We therefore introduce per-character rewards for reinforcement learning, scoring video and audio separately as in OmniNFT~\citep{omnift}. The video reward checks each character's identity and speaking turns, while the audio reward compares the generated speech with the assigned voice sample or dialogue track (Figure~\ref{fig:method}b).

\lead{Identity margins and visual quality.}
Prior work uses rewards to preserve facial identity in generated videos~\citep{ipro,idgrpo}. For motion transfer with a reference video (RV) and target portraits, we treat the original performer's face as a negative reference. To avoid masking identity swaps, we match people by position and body appearance before comparing faces. For character $i$ in each valid frame $f\in\mathcal F_i$, we compare the generated face embedding $e_{i,f}$ with those of the assigned portrait $e_i^{\rm target}$ and the performer $e_{i,f}^{\rm source}$.
\begin{equation}
 d_{i,f}=\cos(e_{i,f},e_i^{\mathrm{target}})-\cos(e_{i,f},e_{i,f}^{\mathrm{source}}),
 \qquad
 \overline d_i=\frac{1}{|\mathcal{F}_i|}\sum_{f\in\mathcal{F}_i}d_{i,f}.
 \label{eq:margin}
\end{equation}
On frames with a confirmed swap, the competing portrait replaces the performer as the negative reference. When all $K$ characters are measurable, we use the soft minimum
\[
 d=-\frac{1}{3}\log\!\left(\frac{1}{K}\sum_{i=1}^K e^{-3\overline d_i}\right).
\]
The soft minimum emphasizes weaker matches, but $d$ can remain positive even when one character's mean margin is negative. To keep visual quality and audiovisual alignment from masking such errors in RV transfer, we cap their combined reward $R_{\mathrm{quality}}$ at zero whenever any $\overline d_i$ is negative or we detect an identity swap.
\begin{equation}
 \begin{aligned}
 R_{\mathrm{quality}}^{\mathrm{RV}} &=
 \begin{cases}
 R_{\mathrm{quality}}, & \min_i\overline d_i\geq 0\ \text{and no identity swap},\\
 \min(R_{\mathrm{quality}},0), & \text{otherwise},
 \end{cases}\\[2pt]
 R_{\video} &=4R_{\mathrm{id}}^{\mathrm{RV}}+0.15R_{\mathrm{quality}}^{\mathrm{RV}}+0.5R_{\mathrm{speaker}} .
 \end{aligned}
 \label{eq:video}
\end{equation}

The identity reward $R_{\mathrm{id}}^{\mathrm{RV}}$ equals $d$ up to $0.30$ and grows more slowly thereafter. The speaker reward $R_{\mathrm{speaker}}$ averages the scores of individual dialogue turns. When the assigned speaker is visible, the turn score increases with that character's speaking probability and decreases with the highest speaking probability among listeners. For off-screen speech, we penalize only the highest speaking probability among visible characters. Appendix~\ref{app:video-pref} details both rewards.

\lead{Voice matching and dialogue reuse.}
A voice sample specifies the timbre for scripted speech, while a dialogue track specifies the utterance to reproduce, including its original timing and pauses. We apply at most one of these rewards per training example.

\begin{subequations}\label{eq:audio}
\lead{Voice matching.}
With one voice sample, we compute $R_{\mathrm{voice}}$ from the cosine similarity between the generated and reference speaker embeddings. With two samples, the generated speech may closely match the assigned voice yet resemble the other speaker even more. We therefore compare each speech segment embedding $h$ with both the assigned reference $a_i$ and the other speaker's reference $a_{i'}$.
\begin{equation}
 \Delta_{\rm voice}=\cos(h,a_i)-\cos(h,a_{i'}).
 \label{eq:voice}
\end{equation}
A positive margin indicates a closer match to the assigned voice. To account for differences in the length and number of turns, we average margins within each turn, then across turns for each speaker. We weight the two speakers equally when computing $R_{\mathrm{voice}}$ from their mean margins.

\lead{Dialogue reuse.}
Even with the correct voice and words, speech can start late or omit a pause. In each requested window, we measure normalized cross-correlation $\rho$ between the generated waveform $y$ and the assigned recording $x$. The alternatives $\mathcal B$ include shifted or reversed copies of $x$ and other speakers' recordings.
\begin{equation}
 \Delta_{\rm reuse}=\rho(y,x)-\max_{\tilde x\in\mathcal{B}}\rho(y,\tilde x).
 \label{eq:reuse}
\end{equation}
This margin measures how much better $y$ matches $x$ than the strongest alternative. Table~\ref{tab:audio-rewards} in Appendix~\ref{app:reward} specifies minimum values for voiced reference duration, $\rho(y,x)$ and $\Delta_{\rm reuse}$. We award a single bonus $R_{\mathrm{reuse}}$ only if every window meets all three thresholds. Appendix~\ref{app:audio-pref} shows how the selected term enters the audio reward $R_{\audio}$.
\end{subequations}

\lead{Joint preference optimization.}
In RV transfer, Eq.~\eqref{eq:video} determines whether each generated clip earns a quality bonus. Preference optimization, however, compares candidates generated from the same inputs. For each modality $m$, we normalize the raw reward $R_m$ around the mean $\overline R_m$ of eligible candidates to obtain an initial weight $\widetilde r_m\in[0,1]$. Even without a quality bonus, a clip with an identity error can score above this mean and receive $\widetilde r_{\video}>0.5$. Relative scores can likewise favor a clip in which the wrong character speaks. To avoid reinforcing either error, we cap the video preference weight after normalization.
\[
 \widetilde r_m=\tfrac12+\tfrac1{10}\operatorname{clip}_{[-5,5]}
 \left(\frac{R_m-\overline R_m}{s_m+10^{-4}}\right),\qquad
 r_{\audio}=\widetilde r_{\audio},\qquad r_{\video}=\min(\widetilde r_{\video},c_{\video}).
\]
For the video reward in RV transfer, $s_m$ is the group standard deviation floored at $0.1$. Otherwise, it is the batch standard deviation of centered rewards for modality $m$. We lower $c_{\video}$ from $1$ to $0.5$ for confirmed speaker attribution errors. In RV transfer, an identity swap or any $\overline d_i<-0.10$ triggers the same cap. If all conclusive RV identity checks in the group fail, the cap may decrease further with error severity (Appendix~\ref{app:video-pref}).

We apply DiffusionNFT~\citep{diffusionnft} to candidates generated by an exponential moving average (EMA) of the policy. After adding noise to their latents, we weight the positive and negative reconstruction losses by $r_m$ and $1-r_m$ for each active modality $m\in E\subseteq\{\video,\audio\}$. An inconclusive RV identity check excludes only video from $E$.
\begin{equation}
 \mathcal L_{\rm pref}=\sum_{m\in E}\left[r_m\mathcal L_m^+ +(1-r_m)\mathcal L_m^-\right].
 \label{eq:pref}
\end{equation}
At the same noisy state, $\Delta v^m=v_\theta^m-v_{\mathrm{EMA}}^m$ is the velocity difference between the current policy and its frozen EMA. With $\beta=0.1$, $\mathcal L_m^+$ and $\mathcal L_m^-$ measure normalized squared reconstruction errors using $v_{\mathrm{EMA}}^m+\beta\Delta v^m$ and $v_{\mathrm{EMA}}^m-\beta\Delta v^m$, respectively. At $r_m=0.5$, the two normalized losses have equal weight. For confirmed identity or speaker attribution errors, the cap thus ensures that the positive video loss receives no more weight than the negative loss, even if the candidate scores above the group mean. The squared reconstruction errors in Eq.~\eqref{eq:pref} implicitly penalize deviations from the EMA velocity through a quadratic term that helps stabilize updates~\citep{diffusionart}. We also regularize the policy toward the frozen QT model's velocity prediction. Appendix~\ref{app:policy-update} details normalization and regularization.
\par
\fontsize{9.5}{10.8}\selectfont
\setlength{\parskip}{2.75pt plus 1pt minus 1pt}
\setlength{\abovedisplayskip}{2pt plus 1pt}
\setlength{\belowdisplayskip}{2pt plus 1pt}
\renewcommand{\arraystretch}{0.93}
\setlength{\abovedisplayshortskip}{2pt}
\setlength{\belowdisplayshortskip}{2pt}
\subsection{On-Policy Distillation with Adaptive Teacher Selection}
\label{sec:distill}

During multi-task preference optimization, gains in audiovisual quality and identity preservation do not always coincide. We therefore select a quality teacher $Q$ based on audiovisual quality and an identity teacher $I$ based on the fraction of RV clips in which all target identities are preserved. Through on-policy distillation (OPD)~\citep{gkd,omniopd}, a single student learns from both RL policies without the cost of training a separate teacher for each combination of references.

\lead{Trajectory-level teacher selection.}
In RV transfer, $I$ matches more target identities overall, yet on some trajectories only $Q$ preserves every character's identity. Even when both teachers pass the identity check, changing only the initial noise can reverse their ranking in visual quality. We therefore compare the two teachers at the start of each trajectory to determine how to supervise early video denoising. As shown in Figure~\ref{fig:method}c, each frozen teacher $k\in\{I,Q\}$ generates a ten-step preview using the student's conditions $\mathcal{C}$ and initial noise $\xi$.

We assign each preview an identity status $s_k$ using the per-character margins from Eq.~\eqref{eq:margin}. An identity swap or a negative mean margin for any character indicates failure ($s_k=-1$). In the absence of either error, the check is inconclusive ($s_k=0$) if any character lacks a measurable mean. If all means are available and nonnegative, we also check each character's last measurable frame to detect identity errors that the mean may conceal. The preview passes ($s_k=1$) if all these margins are nonnegative and fails otherwise.

When both previews pass, we compare the teachers using $d_k=\min_i\overline d_i^{(k)}$, the smallest mean identity margin across characters. This gives priority to the weakest identity match in each preview. If the gap between the two scores exceeds $0.05$, we select the teacher with the larger $d_k$. Otherwise, we favor the teacher with the higher MUSIQ-SPAQ~\citep{musiq,spaq} score $q_k$, breaking ties in favor of $I$.
\begin{equation}
 k_\star(\mathcal{C},\xi)=
 \begin{cases}
 \arg\max_k\,s_k, & s_I\ne s_Q,\\
 \arg\max_k\,d_k, & s_I=s_Q=1,\quad |d_I-d_Q|>0.05,\\
 \arg\max_k\,q_k, & s_I=s_Q=1,\quad |d_I-d_Q|\leq 0.05,\\
 I, & s_I=s_Q=0,\\
 \varnothing, & s_I=s_Q=-1.
 \end{cases}
 \label{eq:teacher-selection}
\end{equation}

\lead{Velocity matching on student trajectories.}
To limit identity leakage from the reference video, we use the decision $k_\star$ in Eq.~\eqref{eq:teacher-selection} to assign early video supervision in RV transfer. As denoising progresses, the student trajectory may diverge from the teacher trajectories, making the previews less informative about later states. We therefore use $Q$ for visual refinement after step 15. Since the previews are scored only on identity and visual quality, $Q$ also supervises audio at every step. With $Q$ supervising both modalities for all other tasks, the teacher for step $j$ and modality $m$ is
\[
 k(j,m)=
 \begin{cases}
 k_\star(\mathcal{C},\xi), & \text{RV transfer},\quad m=\video,\quad j\leq 15,\\
 Q, & \text{otherwise}.
 \end{cases}
\]

The previews determine the source of supervision, while the student generates its own trajectory in 50 Euler steps without tracking gradients. As in DanceOPD~\citep{danceopd}, we match velocities at sampled states along the student trajectory. We sample one audiovisual state $x_j=(x_j^{\video},x_j^{\audio})$ from each RV stage (steps 1--15 and 16--50) and one from the full trajectory for other tasks. Let $\Omega$ denote the set of sampled pairs $(j,m)$ for which $k(j,m)\ne\varnothing$. If both previews fail, we omit only the early video term and retain audio supervision from $Q$ at that step.

For each $(j,m)\in\Omega$, the student $\theta$ and teacher $k(j,m)$ predict velocities $v_\theta^m$ and $v_{k(j,m)}^m$ from the same student state $x_j$ before the Euler update. Omitting the shared inputs $(x_j,\mathcal{C},j)$, we write the velocity matching loss as
\begin{equation}
 \mathcal L_{\rm OPD}=
 \sum_{(j,m)\in\Omega}w_j
 \left\|v_\theta^m-\sg\!\left[v_{k(j,m)}^m\right]\right\|^2_{M_m}.
 \label{eq:opd}
\end{equation}
We average the squared error over valid elements indicated by the mask $M_m$. Each retained term at step $j$ receives weight $w_j$, set to 0.3 for early RV steps, 0.7 for late RV steps and 1 for other tasks. We update only the student's task LoRA and use the student alone at inference.
\suppressfloats[t]
\par\endgroup
\begingroup
\linespread{0.98}\selectfont
\setlength{\parskip}{3pt plus 1pt}
\setlength{\textfloatsep}{9pt plus 1pt minus 2pt}
\setlength{\floatsep}{6pt plus 1pt minus 1pt}
\captionsetup[figure]{skip=3pt}
\titlespacing*{\subsection}{0pt}{7pt}{3pt}
\setcounter{topnumber}{2}
\section{Experiments}
\label{sec:eval}

\subsection{Experimental Setup}
\label{sec:setup}

\lead{Implementation details.}
With limited training data and computational resources, we adapt H3-Base~\citep{h3} using a rank-128 task LoRA. Both supervised stages use AdamW~\citep{adamw} with a global batch size of 64. We run 5,300 multi-task SFT updates at a learning rate of $10^{-5}$, followed by 400 QT updates with linear decay from $6\times10^{-6}$. Starting from the QT model, we optimize audiovisual preferences through RL and select the identity and quality teachers from the same run. We distill their policies into a single student over 100 OPD updates (Appendix~\ref{app:training}). At evaluation time, we use 50 Euler steps and set the shorter side of each frame to 768 pixels.

\lead{Benchmark.}
HumanCtrl-Bench~\citep{humanctrl} comprises 606 test cases across four generation and four editing tasks. We focus on the generation tasks because they test whether models can combine references as the prompt specifies for each character. Appearance control and voice control assess the match to the assigned portraits and voice samples, respectively. Performance transfer requires characters to match their portraits while reproducing the actions in a reference video. Joint control further requires them to deliver scripted dialogue in their assigned voices. We therefore evaluate identity, timbre and script accuracy in joint control, together with endpoint pose when specified. Table~\ref{tab:editing} in Appendix~\ref{app:editing} reports the editing results.

\lead{Baselines and metrics.}
We compare LiveHuman-Omni with H3-Base, Seedance~2.0~\citep{seed20}, Seedance~2.5~\citep{seed25}, Kling~4.0~\citep{kling} and Wan~3.0~\citep{wan30}. For each measure of task fulfillment in Table~\ref{tab:main}, we average scores over test cases with valid results for all six models. To compute the mean rank, we compare outputs pairwise for each test case using the criteria in Appendix~\ref{app:metrics}. We rank models separately for single-person and multi-person scenes within each generation task and weight the eight groups equally. Table~\ref{tab:quality} reports audiovisual quality across the full benchmark.

\subsection{Quantitative Results}
\label{sec:quantitative}

\lead{Overall task fulfillment.}
LiveHuman-Omni ranks second only to Wan~3.0 across the four generation tasks (Table~\ref{tab:main}) and retains this position when editing is included (Appendix~\ref{app:editing}, Table~\ref{tab:editing}). Its mean generation rank improves from 4.75 for H3-Base to 3.00, with gains in both single-person and multi-person scenes for all three tasks that specify a target identity.

\begin{table}[t]
\tabsetup
\caption{\lead{Reference-conditioned generation on HumanCtrl-Bench.} We compute mean rank by weighting the single-person and multi-person groups of all four tasks equally. CER denotes character error rate. Bold and underlined values indicate the best and second-best results, respectively, including ties.}
\label{tab:main}
\footnotesize
\newcommand{\colhead}[1]{\scalebox{0.84}{#1}}
\setlength{\tabcolsep}{1.05pt}
\renewcommand{\arraystretch}{1.22}
\newcommand{\tasktext}[1]{{\fontsize{7.6}{9}\selectfont\bfseries #1}}
\newcommand{\cue}[1]{{\fontsize{7.2}{8.5}\selectfont\color[gray]{0.32}\hspace*{0.55em}#1}}
\newcommand{\taskblock}[3]{\multirow{#1}{*}{\shortstack[l]{\tasktext{#2}\\[1.15pt]#3}}}
\begin{tabular*}{\linewidth}{@{\extracolsep{\fill}}lc*{6}{W{r}{3.55em}}@{}}
\toprule
\colhead{\header{Task}} & \colhead{\header{Measure}} & \multicolumn{1}{c}{\colhead{\header{H3-Base}~\citep{h3}}} & \multicolumn{1}{c}{\colhead{\header{Seedance 2.0}~\citep{seed20}}} & \multicolumn{1}{c}{\colhead{\header{Seedance 2.5}~\citep{seed25}}} & \multicolumn{1}{c}{\colhead{\header{Kling 4.0}~\citep{kling}}} & \multicolumn{1}{c}{\colhead{\header{Wan 3.0}~\citep{wan30}}} & \multicolumn{1}{c@{}}{\colhead{\header{Ours}}}\\
\midrule
\taskblock{3}{Appearance control}{\cue{Identity and clothing}} & Target identity $\uparrow$ & 0.689 & 0.753 & 0.778 & 0.708 & \textbf{0.825} & \underline{0.806} \\
 & Person DINO $\uparrow$ & 0.836 & 0.836 & 0.827 & 0.834 & \underline{0.887} & \textbf{0.892} \\
 & Garment DINO $\uparrow$ & 0.747 & 0.748 & 0.719 & 0.720 & \underline{0.803} & \textbf{0.828} \\
\midrule
\taskblock{2}{Performance transfer}{\cue{Motion from video}} & Target identity $\uparrow$ & 0.338 & \underline{0.780} & 0.774 & 0.740 & \textbf{0.823} & 0.608 \\
 & Endpoint pose $\uparrow$ & 53.253 & 40.904 & \underline{53.477} & 46.035 & 48.155 & \textbf{70.864} \\
\midrule
\taskblock{2}{Voice control}{\cue{Timbre from audio}} & Timbre cosine $\uparrow$ & \underline{0.612} & 0.560 & 0.514 & 0.323 & \textbf{0.631} & 0.610 \\
 & CER (\%) $\downarrow$ & 4.618 & 4.070 & \underline{2.488} & \textbf{2.017} & 6.242 & 8.925 \\
\midrule
\taskblock{4}{Joint control}{\cue{Motion from video,}\\\cue{timbre from audio}} & Target identity $\uparrow$ & 0.336 & 0.787 & \underline{0.813} & 0.762 & \textbf{0.834} & 0.636 \\
 & Endpoint pose $\uparrow$ & \underline{44.327} & 24.296 & 23.423 & 43.898 & 27.463 & \textbf{59.864} \\
 & Timbre cosine $\uparrow$ & \underline{0.577} & 0.550 & 0.492 & 0.281 & \textbf{0.589} & \underline{0.577} \\
 & CER (\%) $\downarrow$ & 6.235 & \textbf{4.078} & 5.566 & \underline{5.547} & 8.814 & 8.230 \\
\midrule[0.60pt]
\tasktext{Mean rank} $\downarrow$ & Generation & 4.750 & 3.562 & 3.438 & 5.000 & \textbf{1.250} & \underline{3.000} \\
\bottomrule
\end{tabular*}
\end{table}
\begin{table}[t]
\centering
\hypersetup{hidelinks}
\captionsetup{skip=4.5pt}
\caption{\lead{Audiovisual quality across all HumanCtrl-Bench tasks.} We report MUSIQ, DOVER++ technical (TQ, $\times100$) and aesthetic quality (AQ), Aesthetic Predictor V2.5 (AP) and LAION aesthetics. AMT-S measures motion smoothness, DINO and CLIP compare adjacent frames, and Subj. and Bg. denote subject and background consistency. Dynamic degree (Dyn.) is the percentage of clips above the VBench motion threshold. \mbox{Audiobox} reports production quality (PQ), content enjoyment (CE), content usefulness (CU) and production complexity~(PC).}
\label{tab:quality}
\fontsize{7.85}{9.58}\selectfont
\renewcommand{\arraystretch}{1.15}
\setlength{\tabcolsep}{0pt}
\setlength{\aboverulesep}{2.2pt}
\setlength{\belowrulesep}{2.2pt}
\newcommand{\val}[1]{\makebox[21pt][r]{#1}}
\newcommand{\wideval}[1]{\makebox[25.5pt][r]{#1}}
\newcommand{\metrichead}[2]{\makebox[#1pt]{\scalebox{.87}{#2}}}
\newcommand{\grouphead}[2]{\multicolumn{#1}{c}{\makebox[0pt]{\scalebox{.89}{\lead{#2}}}}}
\begin{tabular*}{\linewidth}{@{\extracolsep{\fill}}l*{15}{c}@{}}
\toprule
\makebox[72pt][l]{\multirow{2}{*}[-2.1pt]{\lead{Model}}} & \grouphead{5}{Visual quality} & \grouphead{6}{Motion and consistency} & \grouphead{4}{Audiobox Aesthetics~\citep{audiobox}} \\
\cmidrule(l{2pt}r{2pt}){2-6}\cmidrule(l{2pt}r{2pt}){7-12}\cmidrule(l{2pt}r{2pt}){13-16}
 & \metrichead{32}{MUSIQ\,$\uparrow$} & \metrichead{30}{TQ\,$\uparrow$} & \metrichead{24}{AQ\,$\uparrow$} & \metrichead{24}{AP\,$\uparrow$} & \metrichead{31}{LAION\,$\uparrow$} & \metrichead{30}{AMT-S\,$\uparrow$} & \metrichead{27}{DINO\,$\uparrow$} & \metrichead{26}{CLIP\,$\uparrow$} & \metrichead{25}{Subj.\,$\uparrow$} & \metrichead{23}{Bg.\,$\uparrow$} & \metrichead{29}{Dyn.} & \metrichead{25}{PQ\,$\uparrow$} & \metrichead{25}{CE\,$\uparrow$} & \metrichead{25}{CU\,$\uparrow$} & \metrichead{22}{PC} \\
\midrule
H3-Base & \wideval{57.555} & \wideval{$-0.429$} & \val{0.054} & \val{4.591} & \val{5.735} & \val{\lead{0.996}} & \val{0.960} & \val{0.970} & \val{0.960} & \val{0.964} & \wideval{37.954} & \val{7.046} & \val{5.324} & \val{5.914} & \val{3.079} \\
Seedance 2.0 & \wideval{63.152} & \wideval{0.237} & \val{0.059} & \val{4.683} & \val{\lead{6.000}} & \val{\lead{0.996}} & \val{\lead{0.970}} & \val{\lead{0.975}} & \val{\lead{0.967}} & \val{0.961} & \wideval{25.083} & \val{7.074} & \val{5.294} & \val{5.905} & \val{3.415} \\
Seedance 2.5 & \wideval{56.985} & \wideval{$-0.935$} & \val{0.051} & \val{4.703} & \val{5.758} & \val{\lead{0.996}} & \val{0.967} & \val{0.972} & \val{0.965} & \val{0.968} & \wideval{26.403} & \val{6.773} & \val{5.185} & \val{5.484} & \val{4.079} \\
Kling 4.0 & \wideval{\lead{65.762}} & \wideval{\lead{1.623}} & \val{\lead{0.066}} & \val{\lead{5.071}} & \val{5.941} & \val{\lead{0.996}} & \val{0.964} & \val{0.971} & \val{0.966} & \val{\lead{0.969}} & \wideval{32.838} & \val{\lead{7.287}} & \val{\lead{5.475}} & \val{\lead{6.182}} & \val{3.194} \\
Wan 3.0 & \wideval{60.728} & \wideval{0.588} & \val{0.064} & \val{4.865} & \val{5.826} & \val{0.995} & \val{0.960} & \val{0.968} & \val{0.960} & \val{0.964} & \wideval{34.818} & \val{7.068} & \val{5.323} & \val{5.822} & \val{3.847} \\
\midrule
LiveHuman-Omni & \wideval{58.207} & \wideval{$-0.540$} & \val{0.055} & \val{4.648} & \val{5.687} & \val{0.995} & \val{0.958} & \val{0.966} & \val{0.955} & \val{0.958} & \wideval{46.370} & \val{6.958} & \val{5.228} & \val{5.766} & \val{3.524} \\
\bottomrule
\end{tabular*}
\end{table}

\begin{figure}[!hb]
\centering
\includegraphics[width=\linewidth]{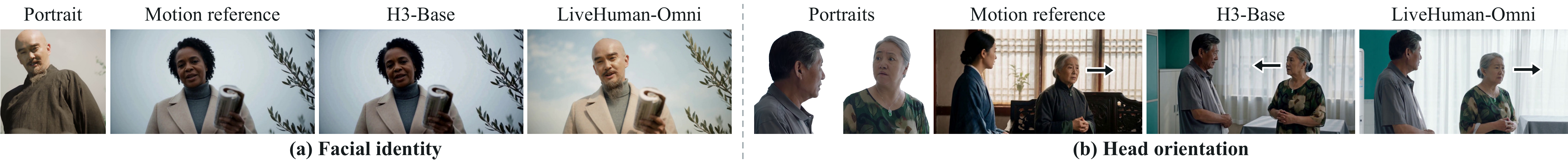}
\caption{\lead{Decoupling identity from motion in performance transfer.} (a)~Both models follow the pose, but H3-Base copies the performer's face while LiveHuman-Omni preserves the target identity. (b)~Both models retain the floral blouse. \mbox{H3-Base} also copies the portrait's leftward head orientation, whereas LiveHuman-Omni matches the performer facing right. Arrows indicate head orientation at the clip midpoint.}
\label{fig:contrast}
\end{figure}

\lead{Identity and motion control.}
In appearance control, LiveHuman-Omni achieves the highest DINO~\citep{dino} similarity scores for both people and clothing. When a motion video is also provided, either visual reference can interfere with the other. H3-Base reproduces the pose in Figure~\ref{fig:contrast}a but also copies the performer's face. In Figure~\ref{fig:contrast}b, the generated character matches the clothing in the portrait but also faces left as in the portrait, even though the performer faces right.

In both performance transfer and joint control, LiveHuman-Omni scores higher than H3-Base on target face similarity and endpoint pose accuracy. Wan~3.0 achieves the highest face similarity in both tasks, while LiveHuman-Omni exceeds the best closed-source endpoint pose score by 17.4 points in performance transfer and 16.0 points in joint control.

The largest gains in identity preservation occur when multiple characters share a motion video (Figure~\ref{fig:control-diagnostics}a). For appearance control, single-person and multi-person scenes show similar mean gains in ArcFace~\citep{arcface} similarity over H3-Base. For performance transfer, however, the mean gain in multi-person scenes is 0.386, more than three times that in single-person scenes (0.121). Joint control, which also specifies each speaker's voice, likewise shows a larger gain in multi-person scenes.
\par
\clubpenalties 2 10000 0\relax

\lead{Joint audiovisual control.}
When the prompt specifies appearance, motion and voice together, target face similarity rises from 0.336 for H3-Base to 0.636 for LiveHuman-Omni, while mean ECAPA-TDNN~\citep{ecapa} timbre similarity remains nearly unchanged (0.577 for both in Table~\ref{tab:main}). In both voice control and joint control, our timbre scores approach those of Wan~3.0 and exceed those of Seedance~2.0, Seedance~2.5 and Kling~4.0, although our character error rate (CER) is higher than H3-Base's.

\begin{figure}[t]
\centering
\includegraphics[width=\linewidth]{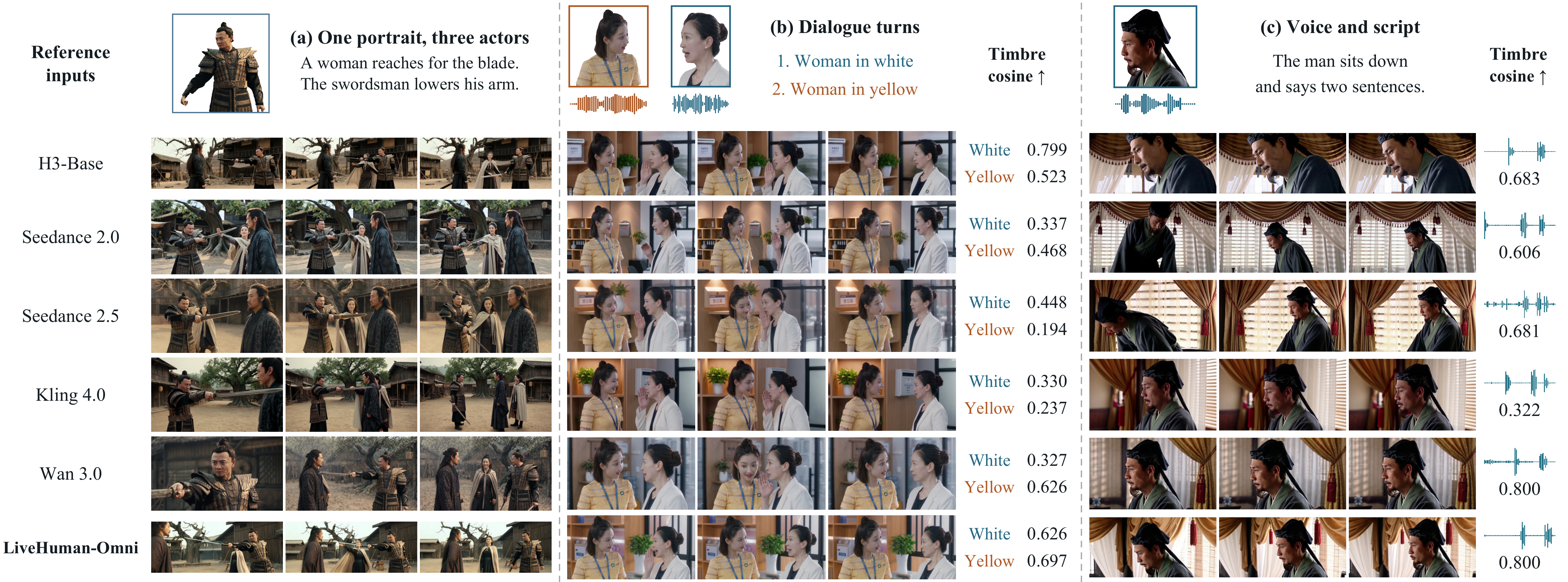}
\caption{\lead{Appearance and voice control in reference-conditioned generation.} (a)~The portrait specifies only the swordsman. (b)~We align each speaker's utterances and compare them with that speaker's assigned voice sample. (c)~The same portrait and voice sample guide both sentences. The rightmost column in~(c) shows the output waveforms. Panels~(b) and~(c) report ECAPA-TDNN~\citep{ecapa} cosine similarity to the assigned sample.}
\label{fig:appearance}
\end{figure}

\begin{figure}[t]
\centering
\includegraphics[width=\linewidth]{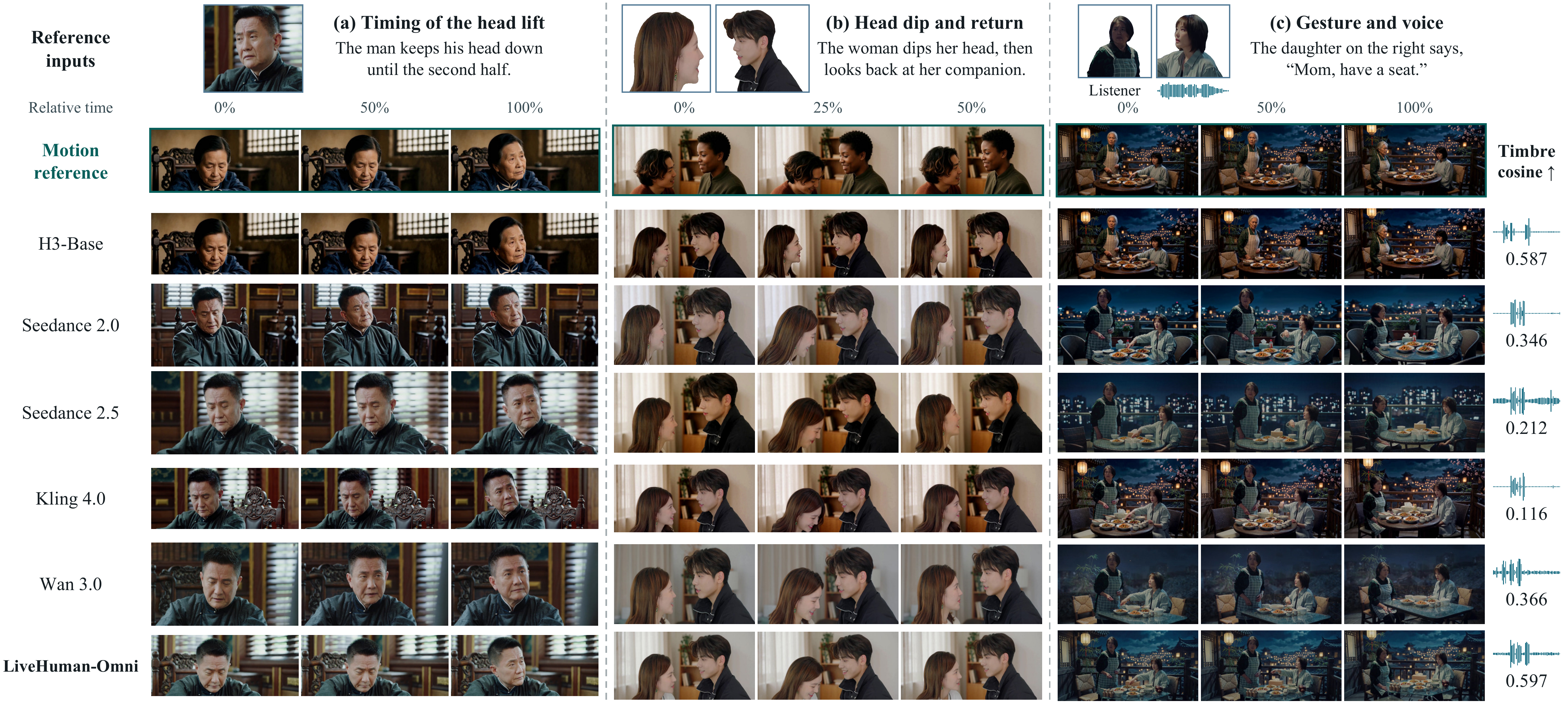}
\caption{\lead{Motion timing and joint audiovisual control.} Frames are aligned by relative time. The motion reference specifies the timing of the head lift in~(a) and the dip and return in~(b). (c)~Mother and daughter share a motion reference. Both should match their portraits, but only the daughter should speak. The rightmost column pairs each waveform with its ECAPA-TDNN~\citep{ecapa} cosine similarity to her voice sample.}
\label{fig:transfer}
\end{figure}

\lead{Audiovisual quality.}
LiveHuman-Omni improves task fulfillment over H3-Base with little change in DOVER++~\citep{dover} aesthetics and Audiobox~\citep{audiobox} production quality across the benchmark (Table~\ref{tab:quality}). LiveHuman-Omni scores higher on MUSIQ~\citep{musiq,spaq} and Aesthetic Predictor V2.5~\citep{aesthetic} but lower on LAION aesthetics~\citep{laionpred}.

Compared with H3-Base, LiveHuman-Omni produces a higher proportion of clips above the VBench~\citep{vbench} motion threshold, with slightly lower subject and background consistency. Neither motion magnitude nor smoothness measures how closely a model follows the reference. Across the six models, AMT-S~\citep{amt} smoothness scores range from 0.995 to 0.996 despite substantial differences in endpoint pose accuracy. Even a smooth sequence with matching endpoints can omit a gesture or reproduce it at the wrong time.

\subsection{Qualitative Comparisons}
\label{sec:transfer}

\lead{Appearance and motion timing.}
Intermediate frames reveal two timing errors that the endpoint scores in Table~\ref{tab:main} can miss. In Figure~\ref{fig:transfer}a, H3-Base retains the female performer's face. Seedance~2.0 and Wan~3.0 generate the man in the portrait, but he has already raised his head by the midpoint. LiveHuman-Omni preserves his identity and matches the reference by delaying the head lift until the second half. A brief movement can also go undetected if the performer returns to the initial pose. In Figure~\ref{fig:transfer}b, LiveHuman-Omni captures the woman's head dip before she looks back at her companion, whereas H3-Base omits it. Without a motion video, the script sets the order of events. In Figure~\ref{fig:appearance}a, our model preserves the swordsman's armor as he lowers his blade only after the woman reaches for it.

\lead{Script accuracy and voice fidelity.}
Figure~\ref{fig:appearance}c shows why Table~\ref{tab:main} measures timbre and script accuracy separately. All six models reproduce both utterances correctly, yet voice similarity ranges from 0.322 to 0.800. Averaging~across~speakers can mask disparities in voice fidelity. In Figure~\ref{fig:appearance}b, H3-Base and LiveHuman-Omni both average 0.66, but the gap between speakers is 0.28 for H3-Base and 0.07 for LiveHuman-Omni.

\lead{Joint audiovisual control.}
Evaluating only the speaker would miss the clearest difference in Figure~\ref{fig:transfer}c. H3-Base and LiveHuman-Omni both reproduce the daughter's invitation with similar voice scores. H3-Base retains the gray hair of the performer playing the mother. LiveHuman-Omni preserves the mother's short dark hair from her portrait as the daughter gestures and the mother sits down. Even when only one person speaks, the model must match both portraits while reproducing the interaction in a shared motion video. Figure~\ref{fig:gallery-multitrack} in Appendix~\ref{app:gallery} extends this setting to two dialogue tracks.

\FloatBarrier
\begin{figure}[t]
\centering
\captionsetup{font=footnotesize}
\includegraphics[width=\linewidth]{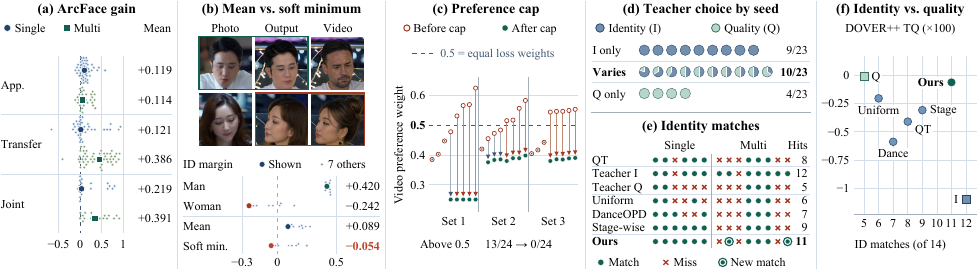}
\caption{\lead{Identity, preference weights and teacher selection.} (a)~Per-case gains in ArcFace similarity over \mbox{H3-Base} on HumanCtrl-Bench. Dark markers show the median gain in each group, and the right column reports the mean.
(b)~In this example, a positive identity margin indicates a closer match to the assigned portrait (green) and a negative margin to the performer in the motion video (red). The identity reward uses the soft minimum of the two margins to emphasize the weaker match. Large dots and rightmost values refer to the displayed video. Small dots represent seven other outputs from the same inputs.
(c)~The dashed line at 0.5 marks equal weights for the positive and negative video losses. Of the 24 candidates that fail the identity check, 13 lie above this line before capping and none afterward.
(d)~Each circle represents a prompt and its references. The two colors show how often each teacher was selected for early video denoising across random seeds. We include only runs in which both previews pass the identity check and $|d_I-d_Q|\leq0.05$.
(e)~Dots and crosses show matches and mismatches per character (Appendix~\ref{app:id-match}). Rings mark matches gained over Stage-wise OPD.
(f)~Matches in~(e) versus mean DOVER++ technical quality ($\times100$) over 17 test cases (Table~\ref{tab:opd-assignment}).}
\label{fig:control-diagnostics}
\end{figure}
\begin{table}[t]
\centering
\hypersetup{hidelinks}
\captionsetup{skip=4.5pt}
\caption{\lead{Ablation of training stages and teacher selection.} We assess quality on 17 test cases and identity on 14 characters in the 11 cases with motion references. ID match is the percentage of characters whose mean ArcFace similarity to the assigned portrait exceeds that to the original performer and every other portrait. SFT and QT denote supervised fine-tuning and quality training. Quality metrics follow Table~\ref{tab:quality}. Bold marks the best result among the four students trained by on-policy distillation (OPD).}
\label{tab:opd-assignment}
\fontsize{8.7}{10.2}\selectfont
\renewcommand{\arraystretch}{1.05}
\setlength{\tabcolsep}{0pt}
\setlength{\aboverulesep}{2pt}
\setlength{\belowrulesep}{2pt}
\newcommand{\score}[2]{\makebox[#1pt][r]{#2}}
\begin{tabular*}{\linewidth}{@{\extracolsep{\fill}}l*{8}{c}@{}}
\toprule
\multirow{2}{*}[-2.2pt]{\lead{Model}} & \multirow{2}{*}[-2.2pt]{ID match (\%)\,$\uparrow$} & \multicolumn{3}{c}{\lead{Visual quality}} & \multicolumn{4}{c}{\makebox[0pt]{\lead{Audiobox Aesthetics~\citep{audiobox}}}} \\
\cmidrule(l{2pt}r{2pt}){3-5}\cmidrule(l{2pt}r{2pt}){6-9}
 & & MUSIQ\,$\uparrow$ & TQ\,$\uparrow$ & AQ\,$\uparrow$ & PQ\,$\uparrow$ & CE\,$\uparrow$ & CU\,$\uparrow$ & PC \\
\midrule
H3-Base & \score{20}{28.6} & \score{28}{59.764} & \score{30}{0.174} & \score{23}{0.059} & \score{23}{7.342} & \score{23}{5.684} & \score{23}{6.377} & \score{23}{2.691} \\
Multi-task SFT & \score{20}{64.3} & \score{28}{57.642} & \score{30}{$-$0.847} & \score{23}{0.051} & \score{23}{6.904} & \score{23}{5.371} & \score{23}{5.790} & \score{23}{3.517} \\
QT & \score{20}{57.1} & \score{28}{58.022} & \score{30}{$-$0.411} & \score{23}{0.053} & \score{23}{6.975} & \score{23}{5.484} & \score{23}{5.898} & \score{23}{3.614} \\
\midrule
Identity teacher $I$ & \score{20}{85.7} & \score{28}{57.954} & \score{30}{$-$1.096} & \score{23}{0.053} & \score{23}{6.867} & \score{23}{5.397} & \score{23}{5.791} & \score{23}{3.650} \\
Quality teacher $Q$ & \score{20}{35.7} & \score{28}{59.191} & \score{30}{$-$0.016} & \score{23}{0.060} & \score{23}{7.044} & \score{23}{5.527} & \score{23}{6.029} & \score{23}{3.497} \\
\midrule
Uniform OPD & \score{20}{42.9} & \score{28}{\lead{59.694}} & \score{30}{$-$0.206} & \score{23}{\lead{0.059}} & \score{23}{6.870} & \score{23}{5.411} & \score{23}{5.843} & \score{23}{3.543} \\
Stage-wise OPD & \score{20}{64.3} & \score{28}{57.613} & \score{30}{$-$0.310} & \score{23}{0.055} & \score{23}{6.840} & \score{23}{5.344} & \score{23}{5.705} & \score{23}{3.679} \\
DanceOPD~\citep{danceopd} & \score{20}{50.0} & \score{28}{58.897} & \score{30}{$-$0.588} & \score{23}{0.055} & \score{23}{7.021} & \score{23}{5.466} & \score{23}{5.945} & \score{23}{3.621} \\
\lead{LiveHuman-Omni} & \score{20}{\lead{78.6}} & \score{28}{58.965} & \score{30}{$-$\lead{0.065}} & \score{23}{0.057} & \score{23}{\lead{7.207}} & \score{23}{\lead{5.562}} & \score{23}{\lead{6.124}} & \score{23}{3.341} \\
\bottomrule
\end{tabular*}
\end{table}
\subsection{Ablation Study}
\label{sec:complement}
\label{sec:analysis}
\label{sec:opd-assignment}

\enlargethispage{4pt}
We examine how identity checks affect preferences and how the choice of teacher affects the student. On eight NVIDIA H-series GPUs, generation averages 10.3 minutes per clip (mean duration 7.8\,s) including decoding and file output. Given this cost, we assess quality on 17 challenging test cases across four generation tasks and joint appearance and voice editing. We assess identity for 14 characters in 11 cases with motion references.

\lead{Effects of supervised adaptation.}
Multi-task SFT raises ID match from 28.6\% for H3-Base to 64.3\% (Table~\ref{tab:opd-assignment}). QT improves DOVER++ TQ ($\times100$) from $-0.847$ to $-0.411$ as ID match falls to 57.1\%. These opposing trends motivate separate identity and quality rewards in preference optimization.

\lead{Identity checks and preference capping.}
Averaging across characters can hide identity errors. In Figure~\ref{fig:control-diagnostics}b, the man's close match to his portrait keeps the mean margin positive in all eight videos, even though the woman more closely resembles the performer in five. The soft minimum gives more weight to the weaker match, bringing the aggregate margin below zero in two of those five videos. In the other three, the man's strong match still masks the error. The per-character check in Eq.~\eqref{eq:video} withholds the quality bonus in all five cases, so visual quality cannot compensate for the mismatch.

Even without this bonus, group normalization can still favor a failed candidate if the others score worse. For example, a candidate in Set~2 of Figure~\ref{fig:control-diagnostics}c has a soft minimum of $-0.045$ but receives a video preference weight of 0.515, favoring the positive branch in Eq.~\eqref{eq:pref}. The cap lowers this weight to 0.379. Across three groups in which all candidates fail the identity check, 13 of 24 receive weights above 0.5 before capping and none do afterward. Thus, even for the highest-scoring candidate in each group, the positive branch receives no more weight than the negative branch.

\lead{Teacher complementarity.}
The two RL policies show complementary gains over QT. The identity teacher $I$ raises ID match from 57.1\% to 85.7\%, while the quality teacher $Q$ improves DOVER++ TQ from $-0.411$ to $-0.016$ (Table~\ref{tab:opd-assignment}). In the final videos, $I$ matches 12 of 14 characters, compared with five for $Q$ (Figure~\ref{fig:control-diagnostics}e). To decide which teacher should supervise early denoising, we examine whether each preview preserves every character's identity. Among preview pairs with conclusive checks for both teachers, at least one passes in 88.0\% of cases, compared with 85.0\% for $I$ and 83.5\% for $Q$ alone (Table~\ref{tab:checks}). Although $I$ matches more characters overall, there are trajectories on which only $Q$ preserves every character's identity. The two teachers thus complement each other even when judged solely on identity preservation.

When both teachers preserve all identities, their ranking by visual quality can still vary with the initial noise, even for the same prompt and references. If the teachers' minimum identity margins differ by at most 0.05, we select the teacher with higher MUSIQ. Of the 23 input sets meeting this criterion for at least two seeds, 10 show a reversal in the teachers' ranking (Figure~\ref{fig:control-diagnostics}d). For these inputs, neither teacher consistently produces the higher-quality preview, which motivates selecting a teacher separately for each trajectory.

\lead{Teacher assignment in OPD.}
To test whether the student benefits from this flexibility, we compare four ways of assigning supervision. At each sampled state, Uniform OPD averages the two teachers' velocity predictions separately for video and audio. Our H3 adaptation of DanceOPD~\citep{danceopd} assigns $I$ to RV transfer and $Q$ to other tasks. The assigned teacher supervises both modalities at one state sampled preferentially from late steps. Stage-wise OPD assigns early RV video supervision to $I$, while LiveHuman-Omni selects $I$ or $Q$ per trajectory. Both methods use $Q$ for later video steps, all audio and all other tasks. If both previews fail the identity check, they omit only the early video term.

\lead{Effect of adaptive selection.}
We compare identity preservation and audiovisual quality to assess how well each student retains the strengths of both teachers (Table~\ref{tab:opd-assignment}). Uniform OPD achieves the highest MUSIQ and DOVER++ AQ scores among the four students, yet its ID match rate is only 42.9\%, compared with 50.0\% for DanceOPD and 64.3\% for Stage-wise OPD. The differences in ID match among these baselines arise entirely in single-person scenes. In multi-person scenes, the three baselines and $Q$ match the same three of the eight characters, whereas $I$ matches those three and four additional characters (Figure~\ref{fig:control-diagnostics}e).

LiveHuman-Omni retains all nine matches achieved by Stage-wise OPD and correctly matches two of these four additional characters, raising the ID match rate from 64.3\% to 78.6\%. These two additional matches occur in distinct two-person scenes in which all three baselines fail to match either identity. For both characters, the face generated by $I$ more closely resembles the assigned portrait, whereas that generated by $Q$ more closely resembles the performer in the motion video. Together with the preview analysis, these results suggest that the student retains more of $I$'s advantage in multi-person scenes when the teacher for early video denoising is selected separately for each trajectory.

The gain in identity matching over Stage-wise OPD is accompanied by an improvement in mean DOVER++ TQ from $-0.310$ to $-0.065$. LiveHuman-Omni also outperforms the other three students on Audiobox PQ, CE and CU (Table~\ref{tab:opd-assignment}). As Figure~\ref{fig:control-diagnostics}f shows, the student's technical quality approaches $Q$'s score of $-0.016$ while the student matches only one fewer character than $I$. With $Q$ supervising later video denoising and audio, adaptive teacher selection during early video denoising thus enables a single student to integrate the strengths of both teachers.
\par\endgroup
\FloatBarrier
\begingroup
\titlespacing*{\section}{0pt}{7pt}{3pt}
\section{Conclusion}
\label{sec:conclusion}

\linespread{0.928}\selectfont\spaceskip=.285em plus .15em minus .115em\looseness=-1\hyphenpenalty=500
We have presented LiveHuman-Omni, a unified audiovisual generation model for controlling appearance, motion and voice in single- and multi-person scenes. To enable independent control of attributes that naturally co-occur in real videos, our Omni data pipeline decouples identity from motion and timbre from spoken content across diverse reference combinations. Although the model learns to combine these references through supervised training, it may still assign a face or voice to the wrong character under complex instructions. We address such mismatches through audiovisual preference optimization with per-character rewards. Since gains in identity preservation and audiovisual quality do not always coincide during reinforcement learning, we employ adaptive on-policy distillation to integrate the strengths of two complementary policies into a single model. Across the four generation tasks of HumanCtrl-Bench, LiveHuman-Omni outperforms H3-Base in overall task fulfillment and is competitive with leading closed-source models. Gains in target face similarity are particularly pronounced when multiple characters share a motion reference. Building on these advances in controllable generation, we aim to further improve overall model performance and strengthen its video editing capabilities.
\par\endgroup
\linespread{1}\selectfont
\setlength{\parskip}{5pt plus 1pt}
\par
\begingroup
\renewcommand{\bibfont}{\fontsize{8.5}{8.75}\selectfont}
\raggedright
\interlinepenalty=10000

\endgroup
\clearpage
\begingroup
\fontsize{9.5}{11.8}\selectfont
\setlength{\parskip}{4pt}
\beginappendix
\section{Supervised Tasks and Reference Combinations}
\label{app:mixture}
\suppressfloats[t]

Table~\ref{tab:task-distribution} groups the 56 configurations used for multi-task SFT and QT into seven task families. Each configuration specifies what the references in $\mathcal{C}$ control. For example, a portrait specifies appearance, while a first frame also fixes the opening view. We count dialogue, music and sound effects as three track types, even when two speakers supply separate dialogue tracks. In task names, T denotes text, R images, V video and A audio. Every task includes a prompt, and 2VA denotes generation of video and audio.

\begin{table}[t]
\tabsetup
\caption{\lead{Distribution of supervised reference combinations.} Each distinct configuration counts once across stages. Percentages refer to the full training set at each stage. Shaded rows report family totals. Audio tracks comprise dialogue, music and sound effects.}
\label{tab:task-distribution}
\label{tab:mix}
\fontsize{8.6}{9.55}\selectfont
\renewcommand{\arraystretch}{1.20}
\setlength{\tabcolsep}{2.8pt}
\begin{tabular}{W{l}{.248\linewidth}W{l}{\dimexpr.429\linewidth-10\tabcolsep\relax}W{r}{.105\linewidth}W{r}{.109\linewidth}W{r}{.109\linewidth}}
\toprule
\header{Visual input} & \header{Audio input} & \multicolumn{1}{c}{\header{Variants}} & \multicolumn{1}{c}{\header{SFT (\%)}} & \multicolumn{1}{c}{\header{QT (\%)}}\\
\midrule
\rowcolor[HTML]{EEEEEE}[2.8pt][2.8pt]\multicolumn{2}{l}{\lead{T2VA}\quad \lead{Text only}} & \lead{1} & \lead{30.72} & \lead{9.26}\\
\rowcolor[HTML]{EEEEEE}[2.8pt][2.8pt]\multicolumn{2}{l}{\lead{TA2VA}\quad \lead{Audio}} & \lead{11} & \lead{12.29} & \lead{5.92}\\
\quad None & Full mix & 1 & 3.98 & 0.63\\
\quad None & Dialogue, effects or 2--3 track types & 6 & 2.16 & 1.36\\
\quad None & Timbre sample & 1 & 3.02 & 3.48\\
\quad None & Timbre with music, effects or both & 3 & 3.13 & 0.45\\
\rowcolor[HTML]{EEEEEE}[2.8pt][2.8pt]\multicolumn{2}{l}{\lead{R2VA}\quad \lead{Images or keyframes}} & \lead{4} & \lead{30.72} & \lead{28.56}\\
\quad Reference images & None & 1 & 12.29 & 13.42\\
\quad First frame & None & 1 & 9.22 & 7.37\\
\quad Last frame & None & 1 & 3.07 & 2.58\\
\quad First and last frames & None & 1 & 6.14 & 5.20\\
\rowcolor[HTML]{EEEEEE}[2.8pt][2.8pt]\multicolumn{2}{l}{\lead{RA2VA}\quad \lead{Images or keyframes with audio}} & \lead{18} & \lead{17.45} & \lead{16.67}\\
\quad Reference images & Timbre sample & 1 & 3.93 & 9.67\\
\quad Reference images & Full mix & 1 & 0.98 & 2.71\\
\quad Reference images & One, two or all three track types & 7 & 1.76 & 4.29\\
\quad First frame & Full mix & 1 & 1.29 & 0.00\\
\quad First frame & Dialogue with or without music & 2 & 2.30 & 0.00\\
\quad Last frame & Full mix & 1 & 1.32 & 0.00\\
\quad Last frame & Dialogue with or without music & 2 & 2.28 & 0.00\\
\quad First and last frames & Full mix & 1 & 1.32 & 0.00\\
\quad First and last frames & Dialogue with or without music & 2 & 2.26 & 0.00\\
\rowcolor[HTML]{EEEEEE}[2.8pt][2.8pt]\multicolumn{2}{l}{\lead{RV2VA / RVA2VA}\quad \lead{Images and performance video}} & \lead{17} & \lead{4.59} & \lead{24.45}\\
\quad Original scene & None & 1 & 1.36 & 9.49\\
\quad Original scene & Full mix & 1 & 1.65 & 2.85\\
\quad Original scene & One, two or all three track types & 7 & 0.82 & 2.58\\
\quad New scene & None & 1 & 0.37 & 6.60\\
\quad New scene & Full mix & 1 & 0.17 & 1.31\\
\quad New scene & Dialogue alone or 2--3 track types & 5 & 0.14 & 1.63\\
\quad New scene, high motion & None & 1 & 0.08 & 0.00\\
\rowcolor[HTML]{EEEEEE}[2.8pt][2.8pt]\multicolumn{2}{l}{\lead{Pose-RV}\quad \lead{Images and per-person pose tracks}} & \lead{1} & \lead{2.07} & \lead{5.20}\\
\rowcolor[HTML]{EEEEEE}[2.8pt][2.8pt]\multicolumn{2}{l}{\lead{TV2VA}\quad \lead{Performance video}} & \lead{4} & \lead{2.16} & \lead{9.94}\\
\quad One actor, original scene & None & 1 & 0.80 & 3.12\\
\quad Two actors, original scene & None & 1 & 0.79 & 3.07\\
\quad One actor, new scene & None & 1 & 0.38 & 1.90\\
\quad Two actors, new scene & None & 1 & 0.19 & 1.85\\
\bottomrule
\end{tabular}
\end{table}
\subsection{Generation from Text (T2VA)}

The prompt alone specifies the characters, setting, actions, camera motion and sound. The model generates the entire shot, including how each voice sounds and when speech accompanies visible actions.

\subsection{Audio-Conditioned Generation (TA2VA)}

\lead{Soundtrack reuse.}
A full mix fixes the soundtrack. Separate tracks fix only the supplied sounds and their timing. The prompt assigns dialogue to speakers and describes the sounds to generate. For example, a recorded door slam fixes when the door closes, while the prompt can still specify the dialogue and music. The six track combinations comprise dialogue alone, effects alone, any pair of track types, or all three.

\lead{Voice control.}
A voice sample specifies the speaker's timbre while the prompt supplies the words. The sample can appear alone, with music, with effects or with both. In the last case, the model produces new speech over two recorded sound layers.

\subsection{Image-Conditioned Generation (R2VA)}

\lead{Reference images.}
Portraits, object images and scene images can jointly specify who picks up a mug, which mug appears and where the action takes place. These images constrain appearance without fixing when any view must occur. The prompt also describes the soundtrack.

\lead{Keyframes.}
A first frame fixes the opening view, so the model continues the depicted action. A last frame fixes the closing view, so the model generates the events leading up to it. With both frames, the action must connect the two views.

\subsection{Generation from Images and Audio (RA2VA)}

\lead{Reference images with sound.}
The same portrait can accompany a voice sample for new dialogue or a full mix for speech timed to a recording. Seven further configurations pair the images with any nonempty subset of dialogue, music and effects. Music alone leaves the dialogue to the prompt. Dialogue alone fixes the words, pauses and turn timing while leaving the surrounding sounds to the model.

\lead{Keyframes with sound.}
A first frame, a last frame or both can each accompany a full mix, dialogue alone or dialogue with music. These nine combinations impose independent visual and audio constraints. With both endpoints and a dialogue track, for instance, the model must connect the frames while matching visible speech to the recording.

\subsection{Performance Transfer with Images (RV2VA and RVA2VA)}

\lead{Motion and appearance.}
In RV2VA, the video specifies actions and camera motion, images specify the target people and optionally the setting, and text specifies the soundtrack. The performers change in all three variants. The scene stays fixed in one variant. The two others change the setting, with one reserved for large movements.

\lead{Performance with recorded sound.}
RVA2VA adds recorded sound to the visual references. The supplied audio fixes both the sounds and their timing. In the original scene, the eight options are a full mix or any of the seven track combinations in RA2VA. For a new scene, the six options are a full mix, dialogue alone, any pair of track types, or all three. With separate dialogue tracks, each character follows the assigned recording.

\subsection{Pose Control (Pose-RV)}

The prompt links each portrait to a pose track and can also specify a scene image. Two tracks may appear in separate videos or in one shared video. When one person sits as the other stands, the assignment determines who performs each action and the tracks determine when the actions overlap. The model generates the soundtrack from text.

\subsection{Text and Performance Video Conditioning (TV2VA)}

The prompt specifies appearance and the video specifies motion. Portraits used to verify the synthetic video do not enter $\mathcal{C}$. The video shows one performer or two interacting performers, whom the prompt assigns to the target characters. For either cast size, the scene can follow the video or change according to the prompt. All four configurations generate audio from text.
\section{Reference Construction and Quality Selection}\label{app:data}

\subsection{Shot Screening}

Table~\ref{tab:screening} separates the initial checks in Figure~\ref{fig:pipeline} from the stricter criteria for the curated subset. We assess visual quality with the SigLIP-based Aesthetic Predictor V2.5~\citep{siglip,aesthetic} and Q-Align~\citep{qalign}. To characterize motion and visibility, we measure mean optical flow magnitude at 2\,fps~\citep{farneback}, count people with YOLO11n~\citep{yoloeleven} and detect faces with SCRFD~\citep{scrfd}. Audiobox Aesthetics~\citep{audiobox} measures audio quality, ImageBind~\citep{imagebind} measures semantic agreement and Synchformer~\citep{syncformer} estimates the audiovisual offset over the shot.

\begin{table}[!ht]
\tabsetup
\caption{\lead{Shot selection criteria.} All retained shots meet the initial criteria. The curated subset also satisfies the second set of requirements and scores at least three of six points in the final block. AP denotes Aesthetic Predictor V2.5.}
\label{tab:screening}
\fontsize{8.8}{10.3}\selectfont
\renewcommand{\arraystretch}{1.11}
\setlength{\tabcolsep}{4pt}
\begin{tabular*}{\linewidth}{@{\extracolsep{\fill}}lll@{}}
\toprule
\header{Scope} & \header{Measure} & \header{Requirement or scoring rule}\\
\midrule
Initial screening & Duration and visual quality & $\geq 3$\,s, AP $\geq 3$ on a 1--10 scale, Q-Align $\geq 0.5$\\
& Audiovisual offset & Absolute offset $\leq 0.5$\,s\\
\midrule
Curated subset & Duration and resolution & $\leq 15$\,s, long edge $\geq 1{,}920$\,px, short edge $\geq 720$\,px\\
& People and visible faces & Equal, positive and constant counts across frames\\
& Image reference & At least one from the same shot or another shot\\
& SyncNet for one visible face & Offset within 3 frames, distance $\leq 8.5$, confidence $\geq 3$\\
\midrule
Cumulative score & AP and Peak-End-Net & One point each at 5.2 and 6.2, respectively\\
& Q-Align & One point at 0.90 and another at 0.95\\
& Mean optical flow magnitude & One point at 3 and another at 5\\
\bottomrule
\end{tabular*}
\end{table}
\subsection{Reference Construction}

\lead{Images.}
A person or object mask must cover at least $128^2$ pixels and 50\% of its bounding box. We require mean brightness $\geq30$, a high-frequency energy ratio $\geq0.0099$ and mask confidence $\geq0.65$. For each candidate, let $s_{\rm aes}$ be the aesthetic score and $s_{\rm img}$ the GME~\citep{gme} similarity between the image and its description. We retain a candidate if
\[
 (s_{\rm aes}\geq3.5\ \text{and}\ s_{\rm img}\geq0.35)\quad\text{or}\quad s_{\rm img}\geq0.50 .
\]
We apply min--max normalization to each score across views of the same person or object and select the view maximizing $0.22\hat s_{\rm aes}+0.78\hat s_{\rm img}$.

For cross-shot portraits, we retain PE-Core-L14-336~\citep{pe} cosine similarities in $[0.78,0.95)$ to exclude weak matches and near duplicates. For the curated subset, Qwen3.8-27B~\citep{q38} compares the query with up to five crops that include the surroundings and may reject all candidates. For a scene reference, we choose a clear frame at 5\%, 50\% or 95\% of the shot.

\lead{Motion videos.}
H3-PDD~\citep{h3pdd} adapts MiniMax-H3 Ref2VA~\citep{h3} through parallel decoding distillation~\citep{pdd} to generate a motion reference in eight steps. We reject identical files and pairs whose durations differ by more than 3\,s. Qwen3.8-Flash-Next~\citep{flash} then checks that the new performer follows the original action.

\lead{Pose tracks.}
We require stable person and face counts to maintain the correspondence between portraits and tracks. We discard a shot if two masks in any frame have an intersection over union of at least 0.5 or if their intersection covers at least 80\% of the smaller mask. To recover missed detections in the curated subset, we initialize tracking with points from a reference mask and propagate the mask in both temporal directions.

We augment a pose sequence with probability 0.75, varying limb lengths by up to $5\%$ and shoulder width, torso length and global scale by up to $3\%$. We propagate displacements along the original bone vectors to dependent joints. Given an augmented sequence, we also translate the skeleton with probability $1/6$ by up to $6.25\%$ of each frame dimension. The transformation stays fixed across frames.

\lead{Audio.}
We store the full mix in 32\,kHz stereo and individual tracks in 32\,kHz mono. A voice sample from another shot must contain at least one second of speech attributed to the intended speaker.

\subsection{Quality and Diversity Selection}

For the curated subset, SyncNet~\citep{syncnet} checks the alignment of speech with lip motion when one face is visible. This local check complements the shot-level audiovisual offset in Table~\ref{tab:screening}. We score eligible clips by counting the thresholds they meet for aesthetics~\citep{aesthetic,peakend}, visual quality and motion. The thresholds accumulate within a measure. For example, a Q-Align score of 0.95 contributes two points. A vision-language model reviews the highest-scoring clip from each episode at 8\,fps for face visibility.

For diversity sampling in Section~\ref{sec:selection}, each eligible series contributes one clip before we allocate further selections in proportion to the square root of its candidate count. A series contributes at most ten clips. Within these limits, farthest-point sampling favors clips that differ from those already selected. We then refresh and deduplicate the image references, verify clothing across shots and regenerate scene references.

We measure visual redundancy by each clip's cosine similarity to its nearest neighbor in the sample, using the features $f_i$ from Section~\ref{sec:selection}. With fixed quotas per series, replacing random sampling with farthest-point sampling reduces the median from 0.791 to 0.730 and the 95th percentile from 0.887 to~0.818.

\subsection{Task Assignment and Verification}

A clip can support a task only if it provides the required references. Voice control requires audible speech and one or two people. Two-person pose control requires both portraits, excludes close-ups and favors wide shots. The high-motion variant is specific to multi-task SFT. It requires a motion score of at least 3, independent of the six-point score in Table~\ref{tab:screening}. We prioritize clips with larger motions and exclude this variant from task reassignment. Before caching latents, we verify durations, media streams, prompt indices and the recording assigned to each speaker. Appendix~\ref{app:assembled-prompts} shows the resulting prompts.

\section{Training Details}
\label{app:training}

\subsection{Training Adapter and Task LoRA}

For each adapted input or output projection $W_0\in\mathbb{R}^{d_{\rm out}\times d_{\rm in}}$ in the attention and feed-forward layers, the task LoRA uses $A\in\mathbb{R}^{r_{\rm L}\times d_{\rm in}}$ and $B\in\mathbb{R}^{d_{\rm out}\times r_{\rm L}}$. The rank $r_{\rm L}$ and scale parameter $\alpha$ are both 128, so $\alpha/r_{\rm L}=1$. With the training adapter $\Delta W_{\text{TA}}$ frozen, the projections are
\begin{equation}
 \begin{aligned}
 \Delta W_{\text{task}} &= BA,\\
 W_{\text{train}} &= W_0+\Delta W_{\text{TA}}+\Delta W_{\text{task}},\\
 W_{\text{infer}} &= W_0+\Delta W_{\text{task}}.
 \end{aligned}
 \tag{\thesection.1}\label{eq:adapters}
\end{equation}
The full and dropout branches in Eq.~\eqref{eq:inverse} share $W_{\text{train}}$. Only $A$ and $B$ receive gradients during supervised adaptation.

\subsection{Multi-Task SFT and Quality Training}

Both stages use AdamW~\citep{adamw} at 768p with a global batch size of 64. Multi-task SFT uses weight decay 0.01 and equal loss weights $\lambda_{\video}=\lambda_{\audio}=1$. QT continues from the same task LoRA but resets the optimizer and increases $\lambda_{\audio}$ to 1.5 while keeping $\lambda_{\video}=1$. Section~\ref{sec:setup} gives the learning rates and update counts.

\subsection{Policy Optimization and Distillation}
\label{app:opd}

\lead{Policy optimization.}
We hold the EMA policy fixed while it generates eight candidates for each of eight input sets with ten Euler steps. After computing preferences within each group of eight candidates, we divide the 64 candidates into two disjoint batches and take one AdamW update per batch. We set the learning rate and weight decay to $10^{-4}$ and clip the gradient norm at 1. The regularizer that penalizes deviations from the frozen QT velocity has weight 0.02. We then update the sampling policy as $\theta_{\mathrm{EMA}}\leftarrow 0.9\theta_{\mathrm{EMA}}+0.1\theta$.

\lead{Distillation.}
For each sampled state, we normalize the squared velocity error separately for video and audio by the number of valid elements in $M_m$. The sum in Eq.~\eqref{eq:opd} runs over the retained pairs $(j,m)\in\Omega$. If both previews fail, the early audio term keeps its weight even though the corresponding video term is absent.

\FloatBarrier
\section{Modality Preferences and the Policy Loss}
\label{app:reward}
\begingroup
\fontsize{9.5}{10.82}\selectfont
\setcounter{equation}{0}
\setlength{\parskip}{2.55pt}
\setlength{\abovedisplayskip}{3pt}
\setlength{\belowdisplayskip}{3pt}
\setlength{\abovedisplayshortskip}{3pt}
\setlength{\belowdisplayshortskip}{3pt}
\titlespacing*{\subsection}{0pt}{7pt}{3pt}
\renewcommand{\theequation}{\thesection.\arabic{equation}}

For two portraits, a shared motion video and two voice samples, we use the motion transfer terms in Table~\ref{tab:reward-rules} and the two-voice term in Table~\ref{tab:audio-rewards}. Reusing recorded dialogue replaces voice matching with waveform comparison. We normalize each reward $R_m$ as in Section~\ref{sec:rl} to obtain the preference weights $r_m$ in Eq.~\eqref{eq:pref}.

\setlength{\intextsep}{7pt}
\begin{table}[!ht]
\centering
\hypersetup{hidelinks}
\captionsetup{skip=5pt}
\caption{\lead{Video reward $R_{\video}$.} The first two groups define shared scores. The remaining three specify task-dependent combinations. In RV transfer, a positive quality contribution requires $\min_i\overline d_i\geq0$ and no identity swap.}
\label{tab:reward-rules}
\fontsize{9.2}{11.0}\selectfont
\renewcommand{\arraystretch}{1.15}
\setlength{\tabcolsep}{3pt}
\setlength{\aboverulesep}{2.1pt}
\setlength{\belowrulesep}{2.1pt}
\newcommand{\termgroup}[2]{\midrule\multicolumn{1}{@{}l}{\makebox[104pt][l]{\lead{#1}}} & #2 & \\[1pt]}
\newcommand{\wc}[1]{\makebox[32pt][r]{#1}}
\begin{tabular*}{.91\linewidth}{@{\extracolsep{\fill}}w{c}{104pt}cw{c}{104pt}@{}}
\toprule
Term & Expression & Weight \\
\termgroup{Quality $R_{\mathrm{quality}}$}{\rule[-10pt]{0pt}{25pt}$z_G(x)=\dfrac{x-\bar{x}_G}{\operatorname{sd}_G(x)+10^{-4}}$}
Frame quality & $z_G(\text{MUSIQ-SPAQ})$ & \wc{0.50}\\
Technical quality & $z_G(100\times\text{DOVER++ TQ})$ & \wc{0.40}\\
Aesthetic quality & $z_G(\text{DOVER++ AQ})$ & \wc{0.10}\\
Audiovisual alignment & $z_G(\text{ImageBind similarity})$ & \wc{0.15}\\
\termgroup{Speech $R_{\mathrm{speaker}}$}{$\pi_s=p_{\rm speak}(i),\quad\pi_o=\max_{k\ne i}p_{\rm speak}(k)$}
Assigned speaker & $\pi_s-0.50$ & \wc{0.25}\\
Listener activity & $\pi_o$ & \wc{$-0.125$}\\
Inactive speaker & $\max(0,0.50-\pi_s)$ & \wc{$-0.25$}\\
Excess listener activity & $\max(0,\pi_o-\pi_s)$ & \wc{$-0.25$}\\
Off-screen speech & $\max_k\,p_{\rm speak}(k)$ & \wc{$-0.25$}\\
\termgroup{Motion transfer (RV)}{}
Target identity & $R_{\mathrm{id}}^{\mathrm{RV}}$ & \wc{4.00}\\
Gated quality & $R_{\mathrm{quality}}^{\mathrm{RV}}$ from Eq.~\eqref{eq:video} & \wc{0.15}\\
Speaking activity & $R_{\mathrm{speaker}}$ & \wc{0.50}\\
\termgroup{Pose control}{}
All identities match & $0.50+0.25R_{\mathrm{id}}^{\mathrm{pose}}+0.20R_{\mathrm{quality}}+R_{\mathrm{speaker}}$ & \wc{1.00}\\
Identity mismatch & $-0.92+0.06R_{\mathrm{id}}^{\mathrm{pose}}$ & \wc{1.00}\\
\termgroup{No identity supervision}{}
Video quality & $R_{\mathrm{quality}}$ & \wc{1.00}\\
Speaking activity & $R_{\mathrm{speaker}}$ & \wc{1.00}\\
\bottomrule
\end{tabular*}\par
\vspace{3pt}
\begin{minipage}{.91\linewidth}
\fontsize{8.6}{10.3}\selectfont
In the set $G$ of valid candidates for a given input, $\bar{x}_G$ and $\operatorname{sd}_G(x)$ are the mean and sample standard deviation. Apply $\tanh$ to the weighted quality sum. For each turn, sum the first four terms for a visible speaker and use only the last for off-screen speech. Unresolved turns score zero. Average over all turns. Pose mismatches count only if another candidate passes.
\end{minipage}
\end{table}
\begin{table}[!ht]
\centering
\hypersetup{hidelinks}
\captionsetup{skip=5pt}
\caption{\lead{Audio reward $R_{\audio}$.} CLAP and Audiobox apply to all tasks. Scripted speech incurs a penalty for transcription errors. At most one term below the divider applies per training example, either a voice reward $R_{\mathrm{voice}}$ or the dialogue reuse bonus $R_{\mathrm{reuse}}$.}
\label{tab:audio-rewards}
\fontsize{9.2}{11.0}\selectfont
\renewcommand{\arraystretch}{1.15}
\setlength{\tabcolsep}{3pt}
\setlength{\aboverulesep}{2.1pt}
\setlength{\belowrulesep}{2.1pt}
\newcommand{\wc}[1]{\makebox[32pt][r]{#1}}
\begin{tabular*}{.91\linewidth}{@{\extracolsep{\fill}}w{c}{104pt}cw{c}{104pt}@{}}
\toprule
Term & Expression & Weight \\
\midrule
Sound alignment (CLAP) & $c=\cos(e_{\rm audio},e_{\rm text})$ & \wc{0.35}\\
Audio quality (Audiobox) & $B-\operatorname{median}_{\rm audible}(B)$ & \wc{0.05}\\
Script error (MOSS) & $1-q_{\rm text}$ & \wc{$-0.35$}\\
\midrule
Single voice (WeSpeaker) & $\cos(h,a_i)-0.50$ & \wc{0.30}\\
Two voices (WeSpeaker) & $(\overline{\Delta}_{\rm voice,1}+\overline{\Delta}_{\rm voice,2})/2$ & \wc{0.10}\\
Dialogue reuse & $\mathbb{I}[\min_j\rho_j\geq0.30,\ \min_j\Delta_{{\rm reuse},j}\geq0.10]$ & \wc{$\approx$0.032}\\
\bottomrule
\end{tabular*}\par
\vspace{3pt}
\begin{minipage}{.91\linewidth}
\fontsize{8.6}{10.3}\selectfont
$B=\mathrm{PQ}+\mathrm{CE}+\mathrm{CU}-\mathrm{PC}$. Subtract the median over audible clips generated from the same inputs and clip the weighted difference to $\pm0.15$ to obtain $A_{\rm box}$. Clip the sum of weighted script and voice terms to $\pm0.35$. Add the reuse bonus once, only if every window $j$ also contains at least 0.30\,s of voiced reference audio.
\end{minipage}
\end{table}
\FloatBarrier

\subsection{Video Preferences}\label{app:video-pref}

\lead{Quality and identity.}
Inspired by the per-metric normalization in JavisDiT++~\citep{javisditpp}, we standardize each score within its candidate group and combine ImageBind~\citep{imagebind} alignment with MUSIQ-SPAQ~\citep{musiq,spaq} and DOVER++~\citep{dover}.

For motion transfer, we match people by box geometry and DINOv2~\citep{dinovtwo} features from the lower 55\% of each box. After the assigned portrait leads in ArcFace~\citep{arcface} similarity, we flag a swap if the same rival outranks both the assigned portrait and the performer in two consecutive sampled frames of that shot. For two characters, the soft minimum in Section~\ref{sec:rl} is
\[
 d=\tfrac12(\overline d_1+\overline d_2)-\tfrac13\log\cosh\!\big(3(\overline d_1-\overline d_2)/2\big).
\]
For $d\leq0.30$, $R_{\mathrm{id}}^{\mathrm{RV}}=d$. Above this threshold, $R_{\mathrm{id}}^{\mathrm{RV}}=0.30+0.5a+0.025\tanh(a/0.05)$ with $a=d-0.30$.

\begin{figure}[t]
\centering
\includegraphics[width=.84\linewidth]{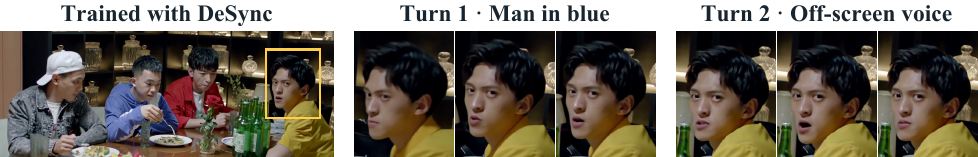}
\caption{\lead{Speaker attribution error under DeSync supervision.} The prompt assigns the first utterance to the man in blue and the second to an off-screen speaker. The listener in yellow exhibits lip movements for both utterances.}
\label{fig:speaker}
\end{figure}

\lead{Speaker activity.}
LR-ASD~\citep{lrasd} estimates speaking probabilities over MOSS~\citep{moss} intervals. For a visible speaker $i$, $\pi_s$ is the speaking probability and $\pi_o$ the largest listener probability, zero without listeners. Unresolved turns contribute zero to $R_{\mathrm{speaker}}$. We exclude DeSync~\citep{mmaudio}, which estimates audiovisual offset using Synchformer~\citep{syncformer}, because timing alone can miss a listener mouthing words assigned to two speakers (Figure~\ref{fig:speaker}).

\lead{Preference caps.}
The gate in Eq.~\eqref{eq:video} affects the raw reward. After normalization, a swap or any $\overline d_i<-0.10$ caps $r_{\video}$ at 0.5. For a visible speaker, $\pi_s<0.20$ or $\pi_o-\pi_s>0.35$ imposes the same cap. If every conclusive RV identity check in the group fails, candidates with $\widetilde r_{\video}\geq0.45$ receive a stricter cap
\begin{equation}
 c_{\video}=0.45-0.20\min(1,\eta/0.40).
 \label{eq:pv}
\end{equation}
The severity $\eta$ is the larger of $\max(0,-0.10-\min_i\overline d_i)$ and the strongest swap evidence, zero without a swap. For each confirmed frame pair, the evidence is the smaller of the two margins by which the rival exceeds both alternatives. With partial observations, confirmed errors give $R_{\video}=4(-0.10-\eta)$ without quality or speech credit. We omit inconclusive video terms.

\lead{Pose control.}
Each pose track locates a person for ArcFace matching, with DINOv2 body features as a fallback. Let $\Delta$ be the cosine similarity to the assigned portrait minus the best competing similarity, or minus the similarity threshold if no rival exists. Frames meeting both similarity and margin thresholds score $(1+\Delta)/2$, mismatches $(-1+\min(0,\Delta))/2$ and confirmed absences $-1$. We skip ambiguous frames. Character $i$ passes if the mean frame score $b_i>0$. For Table~\ref{tab:reward-rules}, $R_{\mathrm{id}}^{\mathrm{pose}}$ is the mean across characters if all pass and $-0.5+0.5\min_i b_i$ if any fail. We omit unresolved cases. If all eight candidates fail, we replace the video preference loss with regression to the frozen QT velocity at the same state, weighted in proportion to $\sigma_t^{\video}|R_{\mathrm{id}}^{\mathrm{pose}}|$. The audio update is unchanged.

\subsection{Audio Preferences}\label{app:audio-pref}

As in OmniNFT~\citep{omnift}, we use CLAP~\citep{clap} for audio-text similarity $c$ and Audiobox Aesthetics~\citep{audiobox} for audio quality. Table~\ref{tab:audio-rewards} specifies how we weight and clip the Audiobox scores to obtain $A_{\rm box}$. We set unused reference terms to zero in
\[
 R_{\audio}=0.35c+A_{\rm box}+\operatorname{clip}_{[-0.35,0.35]}\!\left[R_{\mathrm{voice}}-0.35(1-q_{\rm text})\right]+R_{\mathrm{reuse}} .
\]
\lead{Script accuracy.}
We align MOSS transcripts to the script by turn. For $T$ turns, let $e_j$ be the pronunciation-aware edit cost and $n_j^{\rm ref},n_j^{\rm hyp}$ the script and transcript token counts. Then
\[
 q_{\rm text}=1-\frac{1}{T}\sum_{j=1}^{T}\frac{e_j}{\max(1,n_j^{\rm ref},n_j^{\rm hyp})}.
\]
Unscripted inputs incur no script penalty. For a silent clip with scripted speech, $q_{\rm text}=0$ and $A_{\rm box}=-0.15$.

\lead{Voice matching.}
WeSpeaker~\citep{wespeaker} pretrained on VoxBlink2~\citep{voxblinktwo} embeds pooled speech for a single voice. For two voices, we average $\Delta_{\rm voice}$ in Eq.~\eqref{eq:voice} first within turns, then over turns per speaker. We give both $\overline{\Delta}_{\rm voice,i}$ equal weight in $R_{\mathrm{voice}}$ and omit the term if either is missing.

\lead{Dialogue reuse.}
In window $j$, $\rho_j$ in Eq.~\eqref{eq:reuse} is the peak normalized cross-correlation within $40\,\mathrm{ms}$ of the specified alignment. The bonus is half the median within-group range of quality scores on calibration examples. If any window fails, $R_{\mathrm{reuse}}=0$.

\subsection{Forward Noising and Policy Updates}\label{app:policy-update}

We draw one timestep per group from a 1,000-point grid and add independent noise to each generated endpoint $z^m$. For $\beta=0.1$ and $\Delta v^m=v_\theta^m-v_{\mathrm{EMA}}^m$ at the same noisy state, the reconstruction residuals are
\begin{equation}
\delta_m^+ = x_t^m-\sigma_t^m\bigl[v_{\mathrm{EMA}}^m+\beta\Delta v^m\bigr]-z^m,\qquad
\delta_m^- = x_t^m-\sigma_t^m\bigl[v_{\mathrm{EMA}}^m-\beta\Delta v^m\bigr]-z^m .
\label{eq:residual}
\end{equation}
Let $M_{mi}$ indicate whether element $i$ of modality $m$ is valid, and let $D=\sum_{m,i}M_{mi}$. Following the adaptive loss weighting of DiffusionNFT~\citep{diffusionnft}, we normalize the positive and negative reconstruction losses separately over valid audiovisual latent elements. We pool both modalities even when video preference is disabled. The two normalization factors are
\[
h^+ = \operatorname{sg}\!\left(\max\!\left(10^{-5},\tfrac{1}{D}\sum_{m,i} M_{mi}|\delta_{mi}^+|\right)\right),\qquad
h^- = \operatorname{sg}\!\left(\max\!\left(10^{-5},\tfrac{1}{D}\sum_{m,i} M_{mi}|\delta_{mi}^-|\right)\right).
\]
The normalized losses in Eq.~\eqref{eq:pref} are
\begin{equation}
\mathcal L_m^+ = \frac{5}{\beta D h^+}\sum_i M_{mi}(\delta_{mi}^+)^2,\qquad
\mathcal L_m^- = \frac{5}{\beta D h^-}\sum_i M_{mi}(\delta_{mi}^-)^2 .
\label{eq:rec}
\end{equation}
To regularize the policy, we compare its velocity with the frozen QT prediction at the same state. We compute the mean squared error over valid elements in each modality and average the two errors.
\endgroup
\endgroup
\section{Task-Specific Metrics for Reference Control}
\label{app:metrics}

HumanCtrl-Bench~\citep{humanctrl} evaluates each requested change against the reference that specifies it. For editing, the source video also defines what should remain unchanged. Tables~\ref{tab:main} and~\ref{tab:editing} report the corresponding metrics. Pairwise comparisons additionally assess requirements such as the timing of speech in lip editing.

\subsection{Reference-Conditioned Generation}

\lead{Appearance control.}
ArcFace~\citep{arcface} measures facial similarity to the assigned portrait. DINO~\citep{dino} compares the full person and the clothing separately with the reference images, since a correct face can accompany the wrong outfit.

\lead{Performance transfer.}
Copying the performer can reproduce the motion with the wrong identity. We therefore evaluate the face against the portrait and the pose against the motion video. The endpoint score compares the relative positions of selected body keypoints at the requested start or end frame. When both endpoints are specified, the lower score determines the result.

\lead{Voice control.}
We pool reliable speech segments for each speaker and average ECAPA-TDNN~\citep{ecapa} cosine similarities between windows of that speech and the assigned voice sample. Each speaker contributes equally to the clip score. We omit the timbre score if any speaker lacks a valid score or the measured word error rate exceeds 50\%. Character error rate (CER) is computed separately as the sum of insertions, deletions and substitutions divided by the number of characters in the script.

\lead{Joint control.}
The portrait, motion video and voice sample must guide the same character. We report target identity, timbre cosine and CER, and evaluate endpoint pose only when specified.

\begin{table}[t]
\tabsetup
\caption{\lead{Source-video editing and overall ranks on HumanCtrl-Bench.} The final three rows report mean ranks across the four generation tasks in Table~\ref{tab:main}, the four editing tasks shown here and all eight tasks combined. Bold and underlined values denote the best and second-best results, including ties.}
\label{tab:editing}
\footnotesize
\newcommand{\colhead}[1]{\scalebox{0.84}{#1}}
\setlength{\tabcolsep}{1.2pt}
\renewcommand{\arraystretch}{1.22}
\newcommand{\tasktext}[1]{{\fontsize{7.6}{9}\selectfont\bfseries #1}}
\newcommand{\cue}[1]{{\fontsize{7.2}{8.5}\selectfont\color[gray]{0.32}\hspace*{0.55em}#1}}
\newcommand{\taskblock}[3]{\multirow{#1}{*}{\shortstack[l]{\tasktext{#2}\\[1.15pt]#3}}}
\begin{tabular*}{\linewidth}{@{\extracolsep{\fill}}lc*{6}{W{r}{3.55em}}@{}}
\toprule
\colhead{\header{Task}} & \colhead{\header{Measure}} & \multicolumn{1}{c}{\colhead{\header{H3-Base}~\citep{h3}}} & \multicolumn{1}{c}{\colhead{\header{Seedance 2.0}~\citep{seed20}}} & \multicolumn{1}{c}{\colhead{\header{Seedance 2.5}~\citep{seed25}}} & \multicolumn{1}{c}{\colhead{\header{Kling 4.0}~\citep{kling}}} & \multicolumn{1}{c}{\colhead{\header{Wan 3.0}~\citep{wan30}}} & \multicolumn{1}{c@{}}{\colhead{\header{Ours}}}\\
\midrule
\taskblock{3}{Person replacement}{\cue{Text or image guidance}} & Target identity $\uparrow$ & 0.432 & 0.488 & 0.473 & \underline{0.550} & \textbf{0.694} & 0.228 \\
 & Source garment $\uparrow$ & 0.877 & \underline{0.917} & \textbf{0.920} & 0.728 & 0.805 & 0.897 \\
 & Appearance CLIP $\uparrow$ & 0.254 & 0.252 & 0.237 & \textbf{0.267} & \underline{0.257} & 0.252 \\
\midrule
\taskblock{3}{Appearance + voice}{\cue{Appearance from text,}\\\cue{timbre from audio}} & Appearance CLIP $\uparrow$ & 0.234 & 0.237 & 0.232 & \textbf{0.248} & \underline{0.241} & 0.230 \\
 & Timbre cosine $\uparrow$ & \textbf{0.602} & 0.465 & 0.285 & 0.234 & \underline{0.528} & 0.515 \\
 & CER (\%) $\downarrow$ & 1.635 & \underline{1.487} & 1.645 & \textbf{0.999} & 2.397 & 8.103 \\
\midrule
\begin{tabular}[c]{@{}l@{}}\tasktext{Lip editing}\\\cue{Match recorded speech}\end{tabular} & WER (\%) $\downarrow$ & 65.488 & 16.253 & \textbf{5.185} & 120.068 & 13.508 & \underline{5.546} \\
\midrule
\taskblock{3}{Background editing}{\cue{Scene from an image}} & Background diff. $\uparrow$ & $-0.113$ & 0.008 & \underline{0.208} & \textbf{0.357} & 0.135 & $-0.163$ \\
 & Source identity $\uparrow$ & 0.892 & 0.915 & \textbf{0.969} & 0.889 & 0.891 & \underline{0.938} \\
 & Harmony $\uparrow$ & 0.643 & 0.688 & \underline{0.708} & 0.684 & 0.702 & \textbf{0.715} \\
\midrule[0.60pt]
\multirow{3}{*}{\tasktext{Mean rank} $\downarrow$} & Generation & 4.750 & 3.562 & 3.438 & 5.000 & \textbf{1.250} & \underline{3.000} \\
 & Editing & 3.562 & 3.625 & 4.125 & \underline{3.500} & \textbf{2.375} & 3.812 \\
 & \header{Overall} & 4.156 & 3.594 & 3.781 & 4.250 & \textbf{1.812} & \underline{3.406} \\
\bottomrule
\end{tabular*}
\end{table}
\subsection{Source-Video Editing}
\label{app:editing}

Preserving the source and making the requested change are separate requirements. LiveHuman-Omni learns primarily from pairs constructed for generation, where several attributes can change together. This difference is most apparent in person and background replacement (Table~\ref{tab:editing}).

\lead{Person replacement.}
Image guidance requires the target face and the original clothing. Our same-scene training pairs replace the entire performer, so they provide little supervision for changing identity independently of attire. Relative to H3-Base, source garment similarity rises from 0.877 to 0.897, while ArcFace similarity to the target falls from 0.432 to 0.228. Under text guidance, the two models obtain similar CLIP~\citep{clip} scores against the description.

\lead{Background editing.}
Our cross-scene pairs change both the people and the setting, leaving no direct supervision for replacing the background alone. We subtract DINO similarity to the source background from similarity to the requested scene. The difference of $-0.163$ shows that the output stays closer to the source on average, despite high scores for source identity (0.938) and lighting harmony (0.715).

\begin{figure}[t]
\centering
\includegraphics[width=\linewidth]{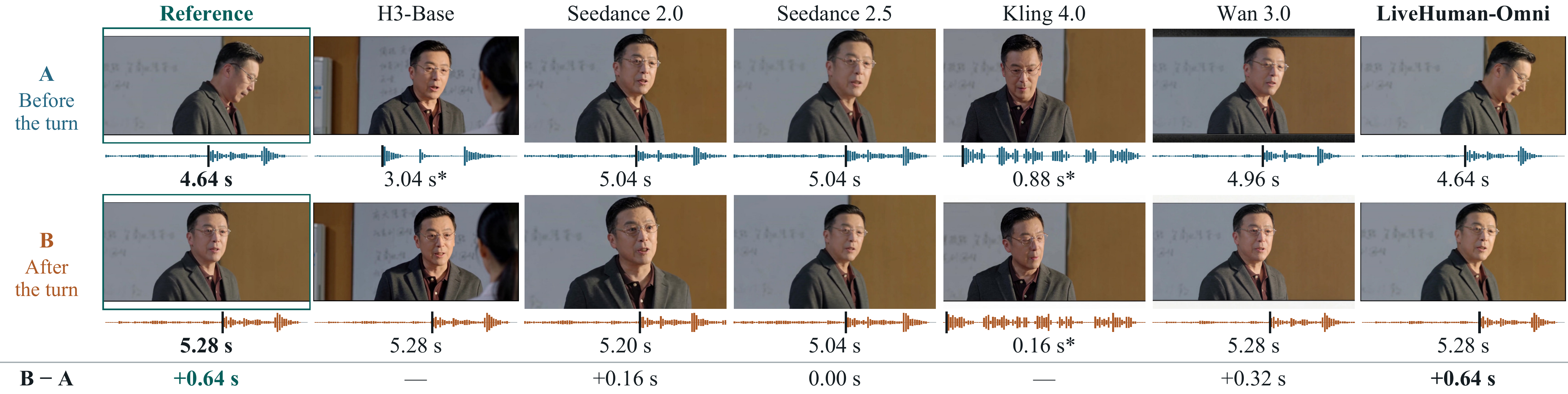}
\caption{\lead{Speech onset alignment in lip editing.} With the source video and script fixed, speech in recording~B begins 0.64\,s later than in recording~A. Black ticks mark speech onsets estimated with Qwen3-ForcedAligner~\citep{qwenasr}. Frames correspond to 0.16\,s after onset. Asterisks indicate transcript mismatches for which onset differences are omitted.}
\label{fig:timing}
\end{figure}
\FloatBarrier
\lead{Appearance and voice.}
During preference optimization and distillation, inputs combining motion videos and voice samples also include portraits. In this task, text specifies appearance and a recording supplies the voice. LiveHuman-Omni has lower timbre similarity and higher CER than H3-Base. Both gaps widen in multi-person scenes, where each voice must match the intended character.

\lead{Lip editing.}
Reusing recorded dialogue requires matching both its words and their timing. Word error rate (WER) counts word edits relative to the number of words in the reference. LiveHuman-Omni obtains 5.546\% WER, close to 5.185\% for Seedance~2.5 and below 65.488\% for H3-Base.

Identical words can accompany different actions depending on when speech starts. Pairwise comparisons therefore assess speech onset and audiovisual lag. In Figure~\ref{fig:timing}, the same utterance begins before the head turn in A and after it in B. LiveHuman-Omni follows the 0.64\,s delay. Seedance~2.0 shifts onset by 0.16\,s and Seedance~2.5 leaves it unchanged.

\begingroup
\fontsize{9.5}{11.1}\selectfont
\setlength{\parskip}{3pt}
\titlespacing*{\section}{0pt}{8pt}{4pt}
\begin{table}[t]
\tabsetup
\fontsize{8.1}{9.7}\selectfont
\setlength{\aboverulesep}{1.6pt}
\setlength{\belowrulesep}{1.6pt}
\captionsetup{skip=3pt}
\caption{\lead{MiMo evaluation of task fulfillment on HumanCtrl-Bench.} Task scores range from 0 to 4. Each model's mean rank weights the single-person and multi-person groups of each task equally.}
\label{tab:mimo}
\setlength{\tabcolsep}{1.32pt}
\begin{tabular*}{\linewidth}{@{\extracolsep{\fill}}l*{6}{W{r}{2.4em}}@{}}
\toprule
\header{Task score} $\uparrow$ & \multicolumn{1}{c}{\header{H3-Base}} & \multicolumn{1}{c}{\header{Seedance 2.0}} & \multicolumn{1}{c}{\header{Seedance 2.5}} & \multicolumn{1}{c}{\header{Kling 4.0}} & \multicolumn{1}{c}{\header{Wan 3.0}} & \multicolumn{1}{c@{}}{\header{LiveHuman-Omni}}\\
\midrule
Appearance & 3.519 & 3.670 & 3.585 & 3.604 & 3.708 & 3.528 \\
Performance & 3.253 & 3.176 & 3.165 & 3.165 & 3.121 & 3.311 \\
Voice & 3.735 & 3.832 & 3.903 & 3.938 & 3.655 & 3.500 \\
Joint control & 3.000 & 3.375 & 3.208 & 3.375 & 2.792 & 3.200 \\
\addlinespace[2pt]
Person replacement & 3.157 & 3.265 & 3.118 & 3.343 & 3.441 & 3.235 \\
Appearance + voice & 3.000 & 3.061 & 2.918 & 3.000 & 3.143 & 2.949 \\
Background & 2.071 & 2.893 & 3.464 & 3.464 & 3.500 & 2.375 \\
\midrule
Mean rank $\downarrow$ & 4.143 & 3.214 & 3.714 & 2.714 & 3.250 & 3.964 \\
\bottomrule
\end{tabular*}
\end{table}
\section{Supplementary Evaluation with MiMo}
\label{app:mimo}

MiMo-V2.6-Flash-MOPD~\citep{mimomopd} evaluates each output against the prompt and all supplied references. HumanCtrl-Bench~\citep{humanctrl} uses this assessment for four generation and three editing tasks. Lip editing requires separate timing and synchrony checks. In Table~\ref{tab:mimo}, LiveHuman-Omni scores higher than H3-Base on three of the four generation tasks. The largest increase is in joint control, where the two models score 3.200 and 3.000, respectively. The corresponding metrics in Table~\ref{tab:main} show closer matches to the target faces and poses at the same mean timbre similarity of 0.577.
\par\endgroup
\FloatBarrier
\begingroup
\fontsize{9.5}{11.0}\selectfont
\setlength{\parskip}{3pt}
\setlength{\intextsep}{4pt}
\titlespacing*{\section}{0pt}{8pt}{3pt}
\captionsetup[table]{skip=3pt}
\titlespacing*{\subsection}{0pt}{5pt}{2.5pt}
\section{Additional Analysis of Teacher Selection}
\label{app:validation}

\subsection{Character Identity Matching}
\label{app:id-match}

Target identity in Table~\ref{tab:main} measures similarity to the assigned portrait. For ID match in Table~\ref{tab:opd-assignment} and Figure~\ref{fig:control-diagnostics}e, we associate faces by screen position and average ArcFace~\citep{arcface} cosine similarity to each reference over valid frames. A character counts as a match only if the assigned portrait scores higher than both the performer in the motion video and every other portrait.

\subsection{Teacher Complementarity}

\begin{table}[!ht]
\tabsetup
\fontsize{8.5}{9.7}\selectfont
\setlength{\aboverulesep}{1.6pt}
\setlength{\belowrulesep}{1.6pt}
\captionsetup{skip=3pt}
\caption{\lead{Identity checks on paired teacher previews.} Both teachers receive the same prompt, references and initial noise. The pass rates in Section~\ref{sec:complement} are computed on the 200 pairs with conclusive identity judgments for both teachers.}
\label{tab:checks}
\renewcommand{\arraystretch}{1.03}
\begin{tabular*}{.88\linewidth}{@{\extracolsep{\fill}}l*{4}{W{r}{1.55em}}@{}}
\toprule
&\multicolumn{3}{c}{\header{Quality teacher}} & \\
\cmidrule(lr){2-4}
\header{Identity teacher} & \multicolumn{1}{c}{Pass} & \multicolumn{1}{c}{Fail} & \multicolumn{1}{c}{Inconclusive} & \multicolumn{1}{c@{}}{Total}\\
\midrule
Pass & 161 & 9 & 6 & 176\\
Fail & 6 & 24 & 1 & 31\\
Inconclusive & 3 & 1 & 88 & 92\\
\midrule
Total & 170 & 34 & 95 & 299\\
\bottomrule
\end{tabular*}
\end{table}

Figure~\ref{fig:control-diagnostics}e counts individual matches. The preview check in Section~\ref{sec:distill} requires every character to match. Among the 200 conclusive pairs in Table~\ref{tab:checks}, both teachers pass in 161, only $I$ in nine and only $Q$ in six. Selecting $Q$ in these six pairs increases the number of passing previews from 170 with $I$ alone to 176 under Eq.~\eqref{eq:teacher-selection}.

When both teachers pass and $|d_I-d_Q|\leq0.05$, selecting by MUSIQ-SPAQ~\citep{musiq,spaq} instead of the larger identity margin changes 47 of 130 assignments, 23 in favor of $I$ and 24 in favor of $Q$. Across these 130 pairs, the mean MUSIQ-SPAQ score of the selected previews rises from 64.04 to~64.59.
\par\endgroup
\clearpage
\section{Additional Qualitative Examples}
\label{app:gallery}

\begin{figure}[!htp]
\centering
\includegraphics[width=\linewidth]{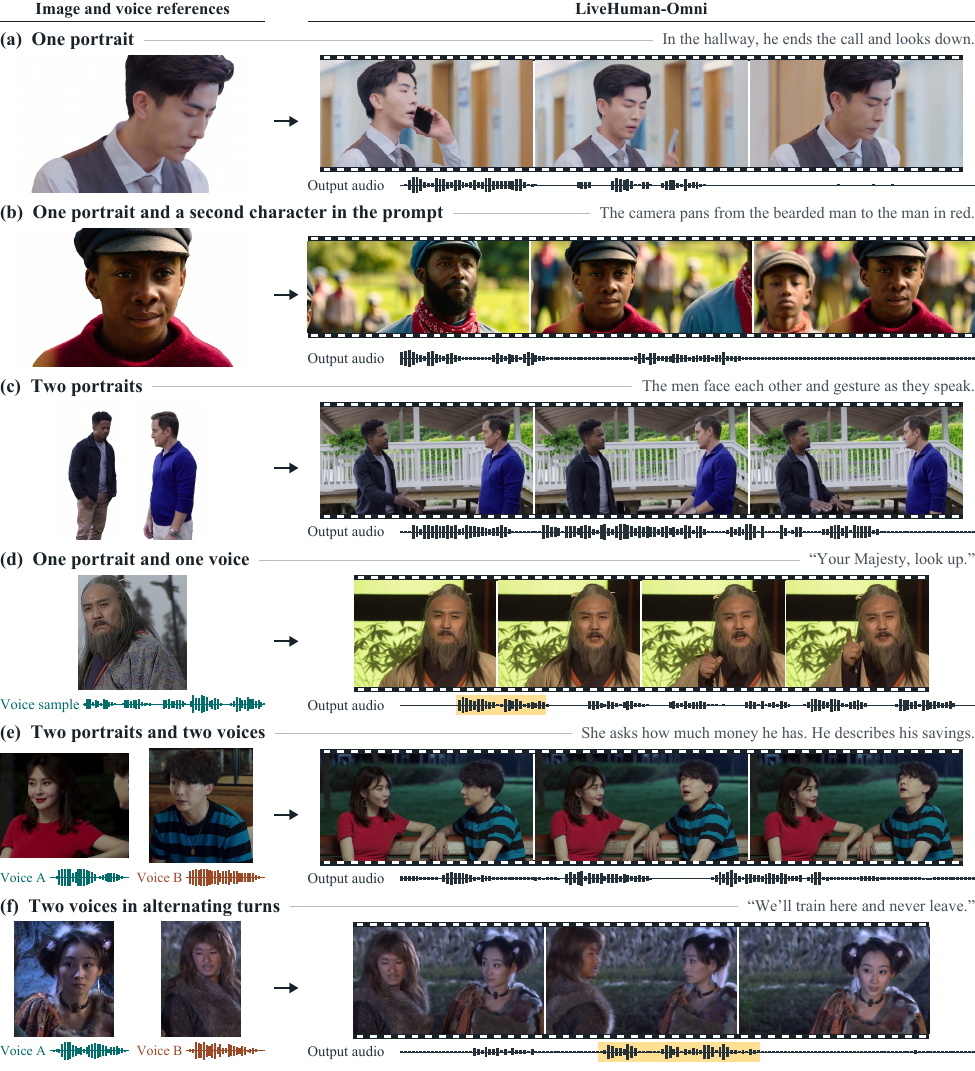}
\caption{\lead{Portrait and voice conditioning.} In (b), a portrait specifies the man in red and the prompt describes the bearded man. In (d), the generated speech includes an introductory form of address absent from the voice sample. In (f), the man on the left speaks first in voice B and the woman responds in voice A.}
\label{fig:gallery-portraits}
\end{figure}

\begin{figure}[tp]
\centering
\includegraphics[width=\linewidth]{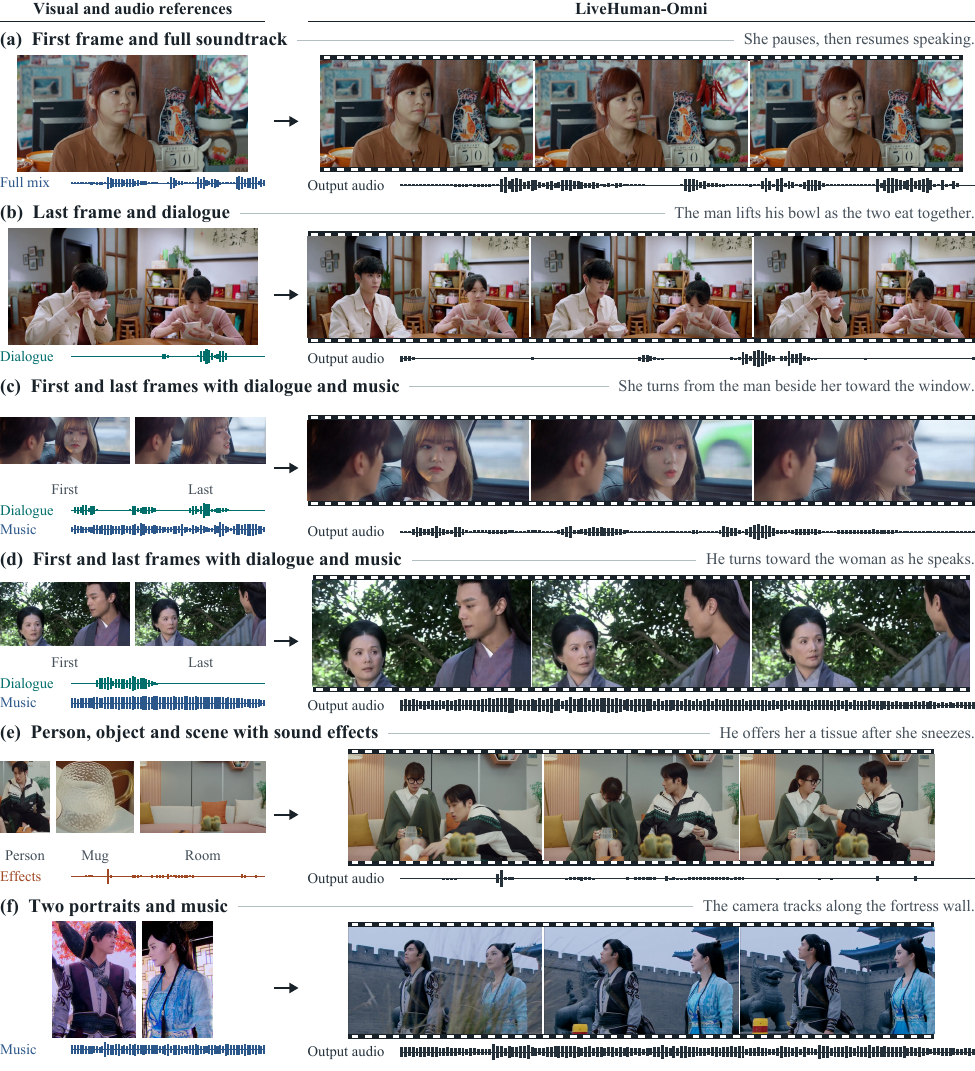}
\caption{\lead{Keyframes, object references and recorded audio.} Filmstrips in (a--d) include both generated endpoints. The input images constrain the first frame in (a), the last frame in (b) and both frames in (c) and (d). The references in (e) specify a person, a mug and a room. Panel (f) combines two portraits with a music track.}
\label{fig:gallery-soundtracks}
\end{figure}

\begin{figure}[tp]
\centering
\includegraphics[width=\linewidth]{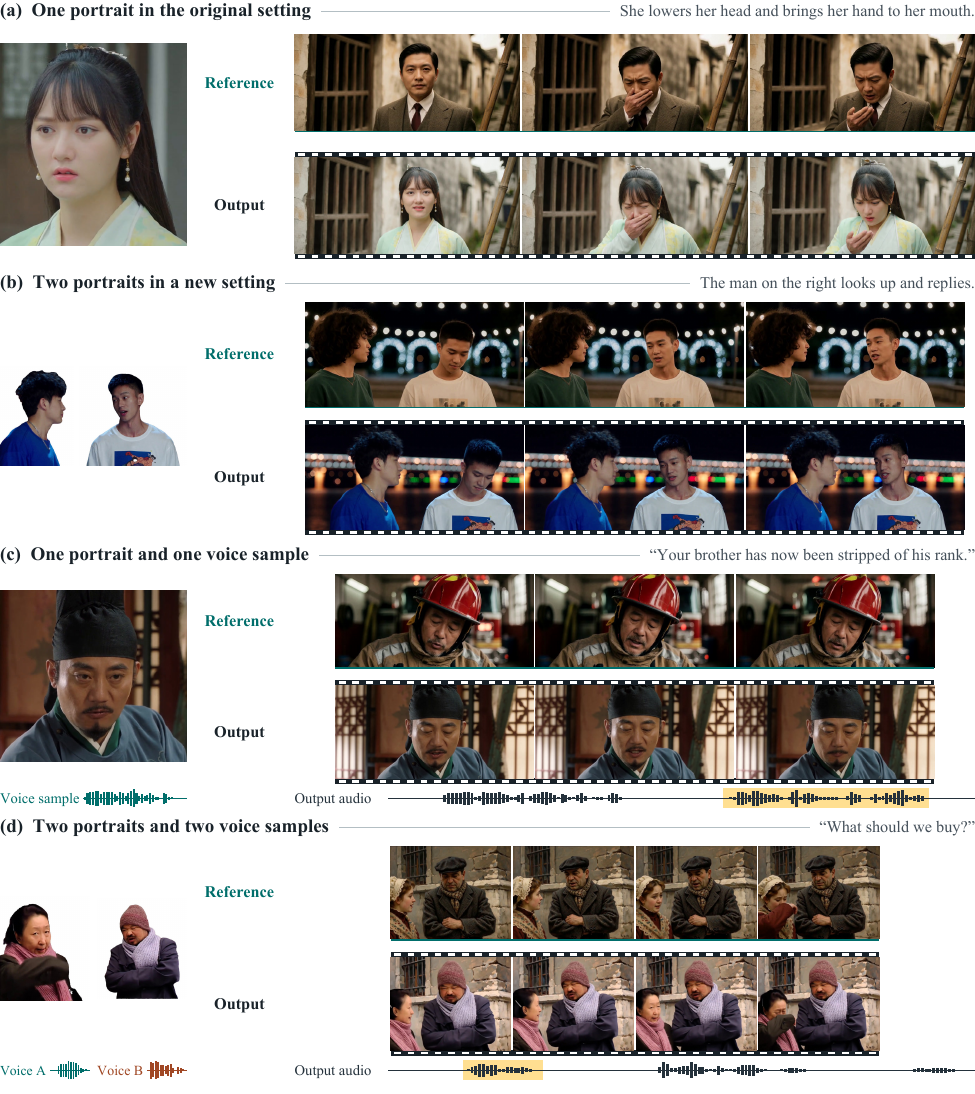}
\caption{\lead{Performance transfer with portrait and voice references.} Columns align reference and generated frames in time. The generated characters reproduce the gesture in (a) and the upward glance in (b). In (c), a pause separates the speaker's two utterances. In (d), the man's question precedes the woman's sleeve movement.}
\label{fig:gallery-motion}
\end{figure}

\begin{figure}[tp]
\centering
\includegraphics[width=\linewidth]{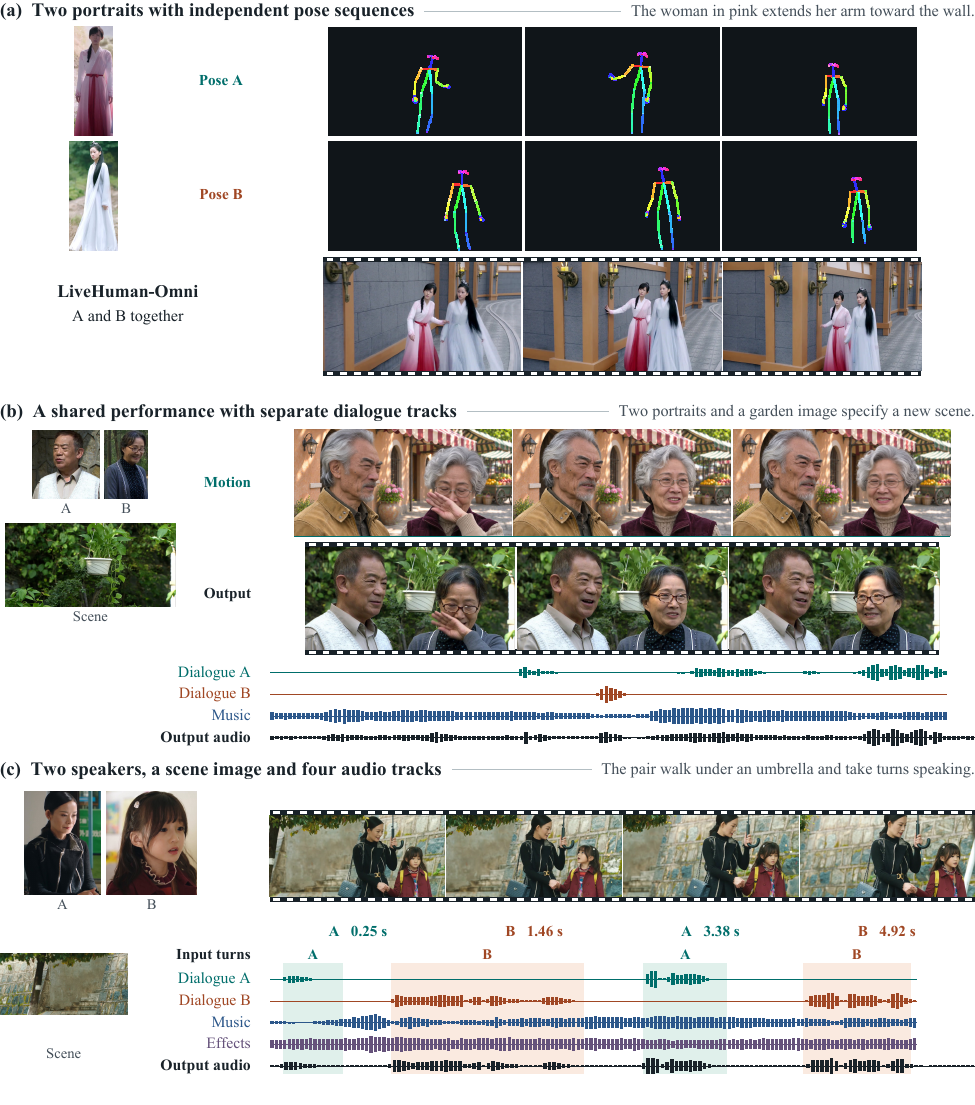}
\caption{\lead{Motion and dialogue control for two characters.} Each portrait has a separate pose sequence in (a), whereas a single video specifies both performances in (b). The four frames in (c) correspond to successive dialogue turns. Shading aligns the specified speech intervals across the input tracks and the output mix. Each waveform has an independent amplitude scale.}
\label{fig:gallery-independent}
\end{figure}

\begin{figure}[tp]
\centering
\includegraphics[width=\linewidth]{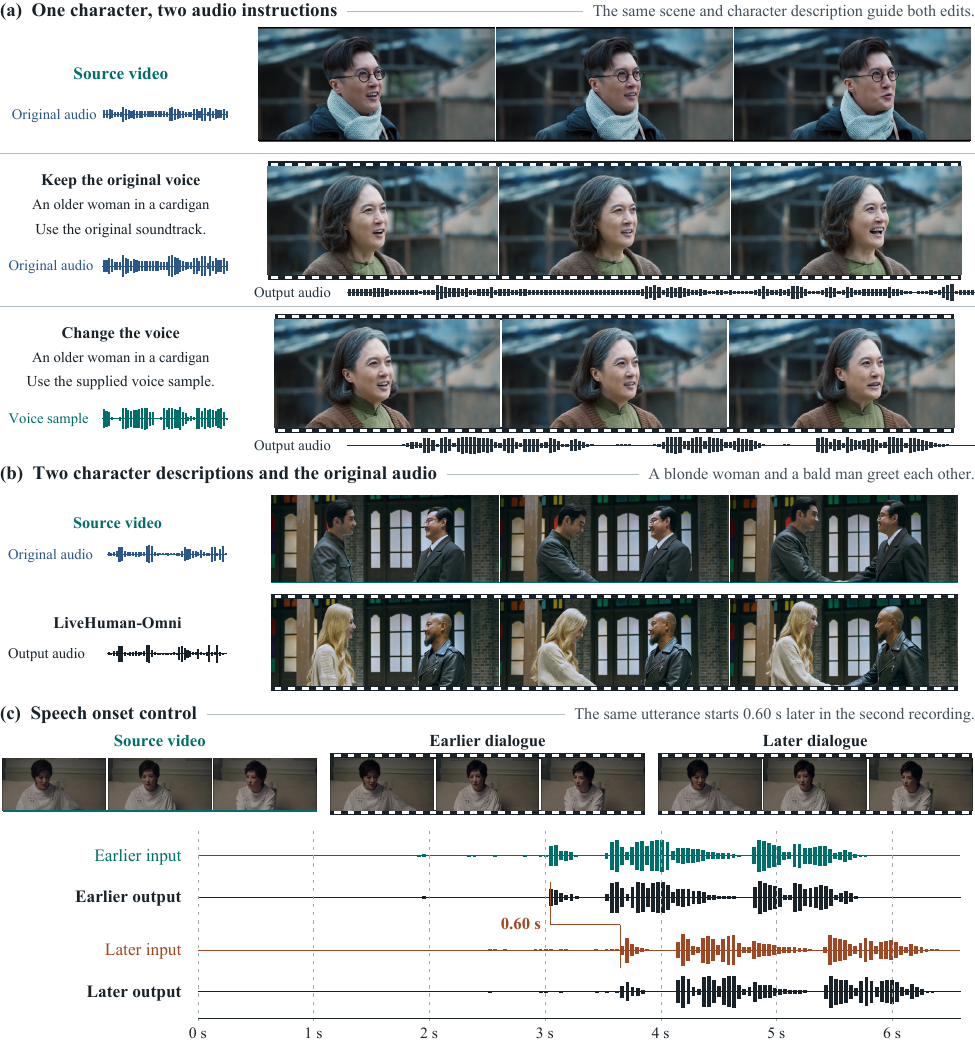}
\caption{\lead{Video editing with audio constraints.} Panel (a) specifies the same replacement character with either the original soundtrack or a separate voice sample. In (b), the prompt describes both replacement characters. In (c), two recordings of the same utterance condition the same video, with a 0.60~s delay in the second recording. Cross-correlation of the output amplitude envelopes, computed from root mean square values in 10~ms windows, yields the same delay.}
\label{fig:gallery-edits}
\end{figure}

\begin{figure}[tp]
\begin{minipage}{\linewidth}
\fontsize{9.5}{11.8}\selectfont
\lead{Voice timbre and dialogue reuse.}
Figures~\ref{fig:gallery-audio}d and~\ref{fig:gallery-audio}e both include separate music and effects tracks. In (d), the dialogue recording fixes the woman's words and the pauses between phrases. In (e), the voice sample specifies the man's timbre, while the prompt specifies that he asks to call home. In Figures~\ref{fig:gallery-audio}--\ref{fig:gallery-multitrack}, the timed input tracks and the output mix share a time axis. We normalize each amplitude envelope separately.
\end{minipage}
\par\vspace{8pt}
\centering
\includegraphics[width=0.98\linewidth]{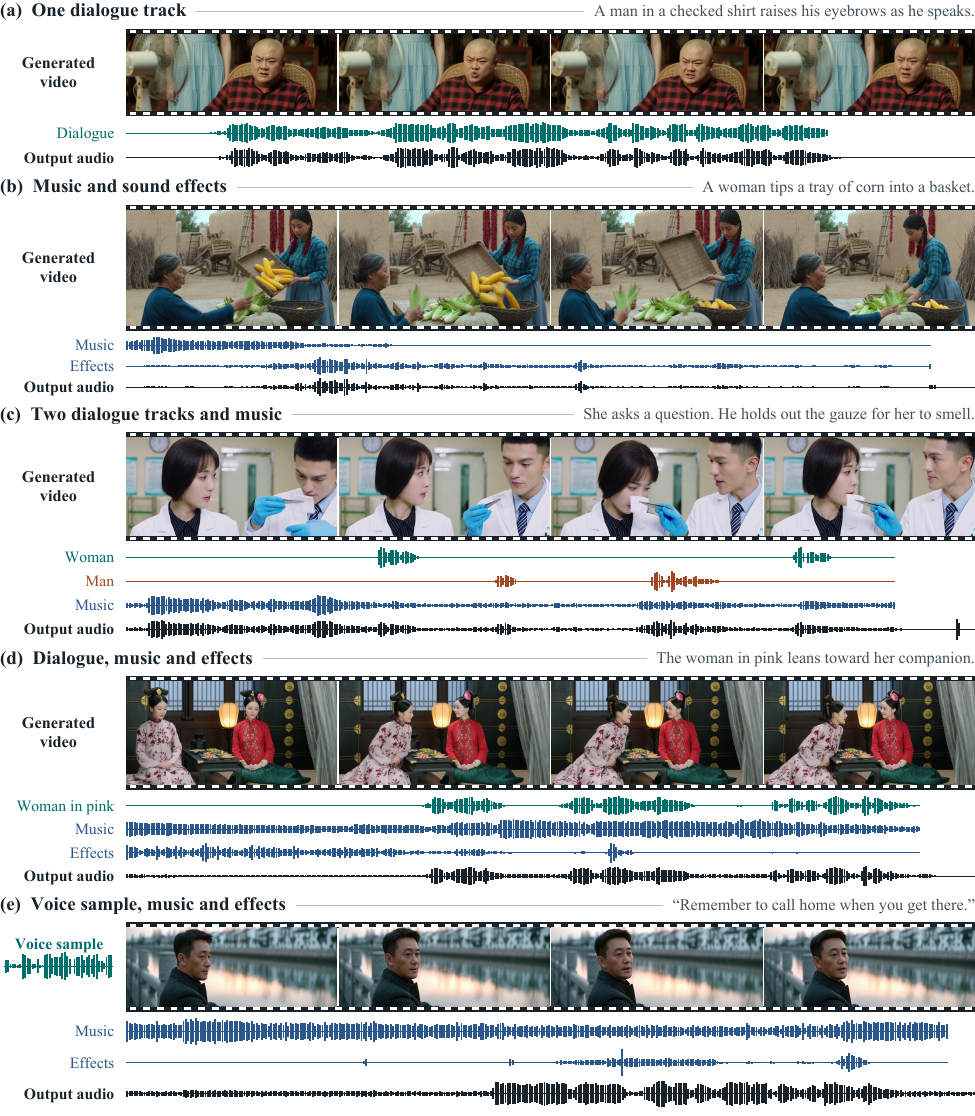}
\caption{\lead{Audio conditioning without visual references.} Text specifies all five scenes. Recorded dialogue supplies the speech in (a), (c) and (d). The sound effects in (b) include corn falling into a basket. In (e), the voice sample has its own time axis, and the quotation is a translation of the scripted dialogue.}
\label{fig:gallery-audio}
\end{figure}

\begin{figure}[tp]
\begin{minipage}{\linewidth}
\fontsize{9.5}{11.8}\selectfont
\lead{Dialogue turns and visible reactions.}
In Figure~\ref{fig:gallery-keyframes}c, two keyframes define the opening and closing views, and two dialogue tracks specify three turns. The woman's track contains her opening remark and her response to the man's interjection. A motion video can further specify how the speakers react to one another. In Figure~\ref{fig:gallery-multitrack}b, the woman turns toward her colleague before he looks back at her. LiveHuman-Omni preserves this sequence in a new setting at a hotel reception desk. Separate tracks supply the piano music and ambient sound.
\end{minipage}
\par\vspace{8pt}
\centering
\includegraphics[width=0.98\linewidth]{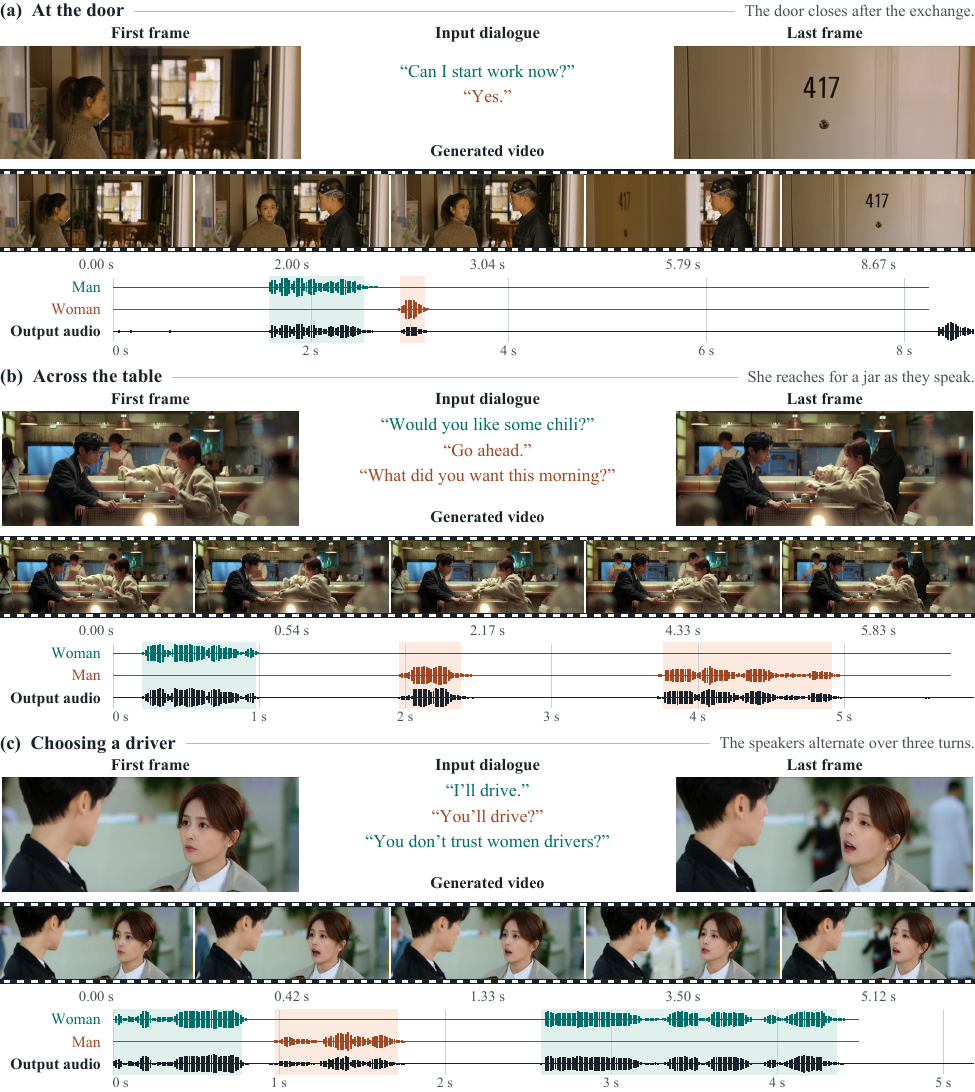}
\caption{\lead{Endpoint constraints with separate dialogue tracks.} Above each filmstrip, the two input keyframes correspond to the first and last generated frames in the strip. Colors associate each translated utterance with its input track. Shading indicates speech intervals. In (a), the sound of the door closing follows both speakers' final utterances.}
\label{fig:gallery-keyframes}
\end{figure}

\begin{figure}[tp]
\centering
\includegraphics[width=\linewidth]{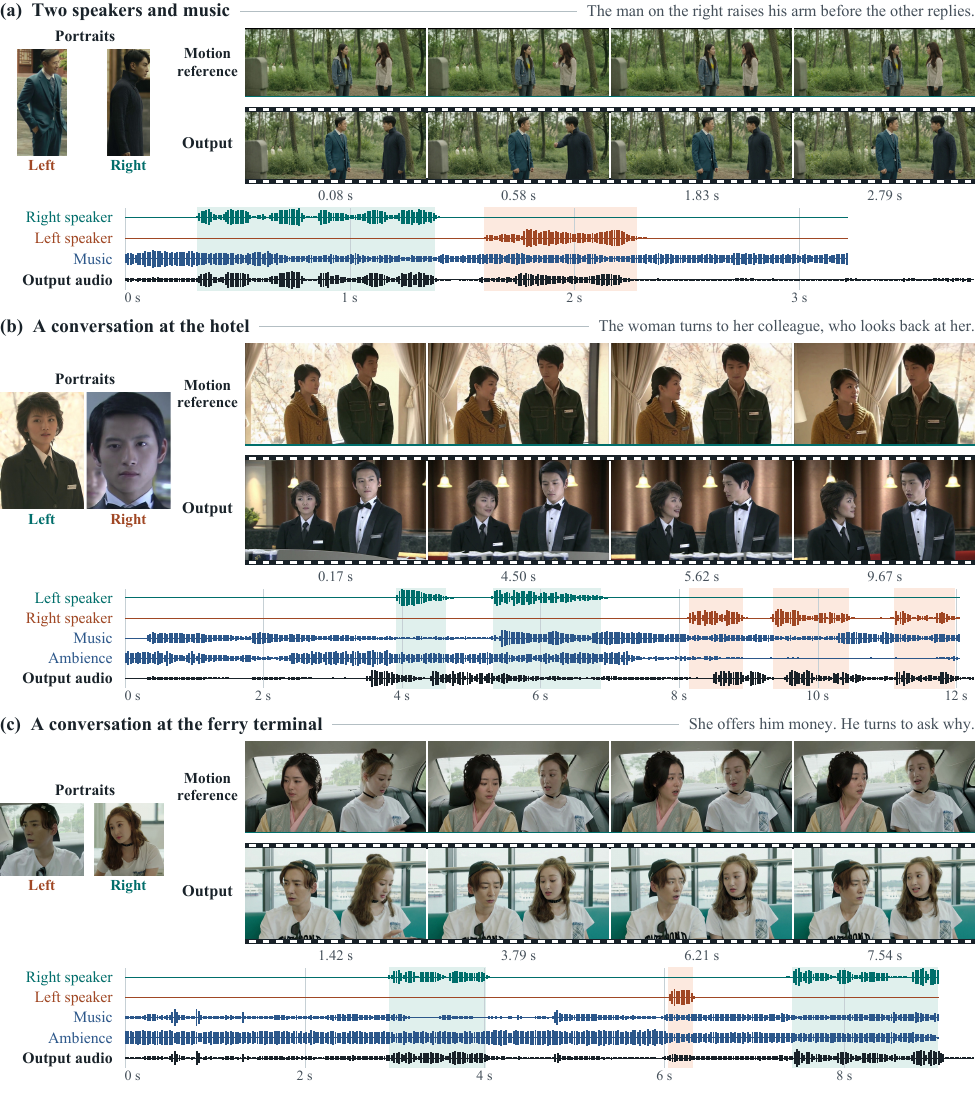}
\caption{\lead{Two portraits, a shared motion reference and separate audio tracks.} Columns align reference and generated frames in time. Left and right denote speaker positions in the output. The speaker on the right initiates the exchange in (a) and (c), and the speaker on the left in (b). Shading indicates input speech intervals. In (b) and (c), the prompt specifies a new setting and a fourth track supplies ambient sound.}
\label{fig:gallery-multitrack}
\end{figure}

\begin{figure}[tp]
\begin{minipage}{\linewidth}
\fontsize{9.5}{11.8}\selectfont
\lead{Assigning actions to two characters.}
Figure~\ref{fig:gallery-poses} fixes the portraits and motions in each scene. The prompt assigns actions by video index for separate pose videos and by initial position for a shared video. Both outputs in (a) show the woman reaching out to take the ticket from the conductor. In both versions of (b), the woman approaches while the man stays in place. Figure~\ref{fig:gallery-actions} shows transfer from filmed and illustrated performances, including a dancer following an animated figure in (e).
\end{minipage}
\par\vspace{8pt}
\centering
\includegraphics[width=0.98\linewidth]{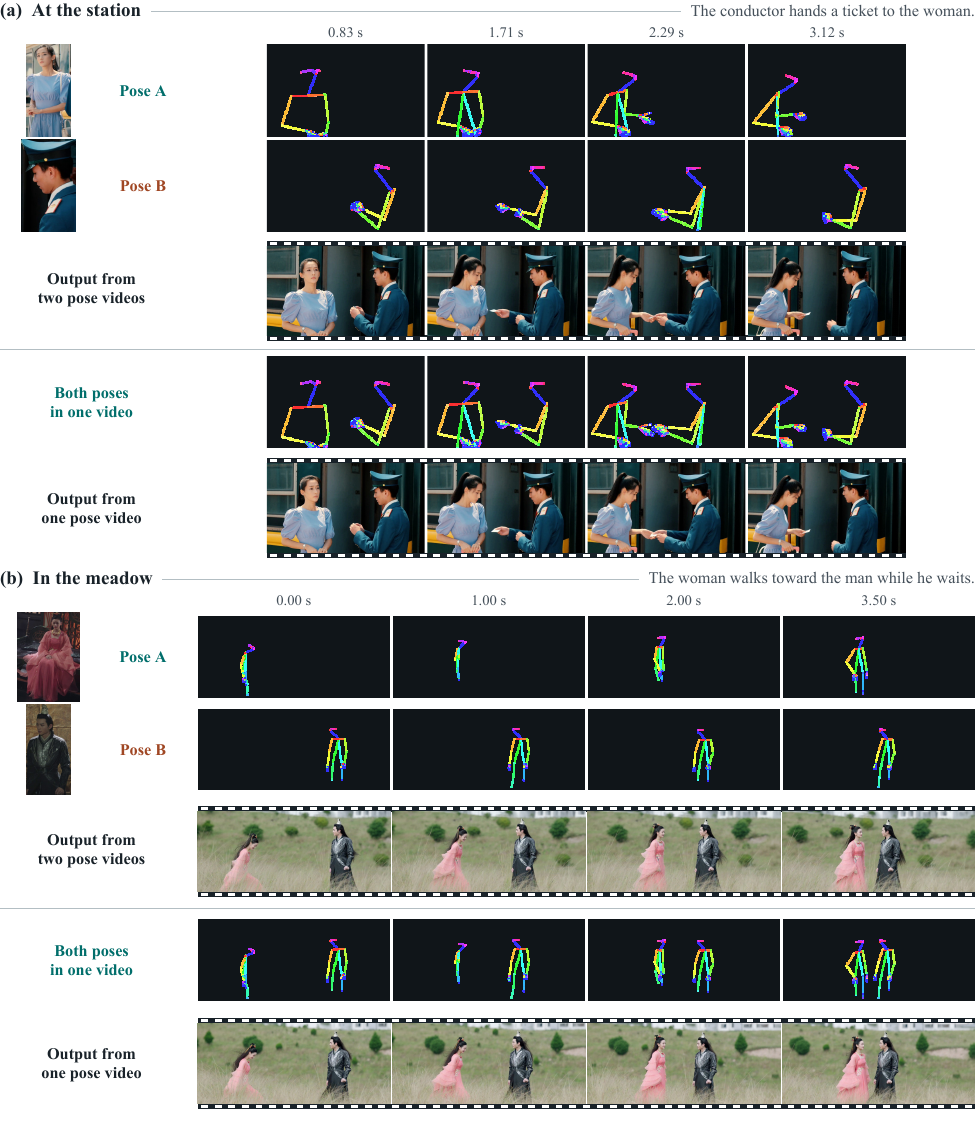}
\caption{\lead{Individual and shared pose references.} The upper filmstrip shows generation from two pose videos, one per person. The lower filmstrip shows generation from one video containing both skeletons. Each column corresponds to the same instant under both conditions. Pose traces are thickened for visibility.}
\label{fig:gallery-poses}
\end{figure}

\begin{figure}[tp]
\centering
\includegraphics[width=\linewidth]{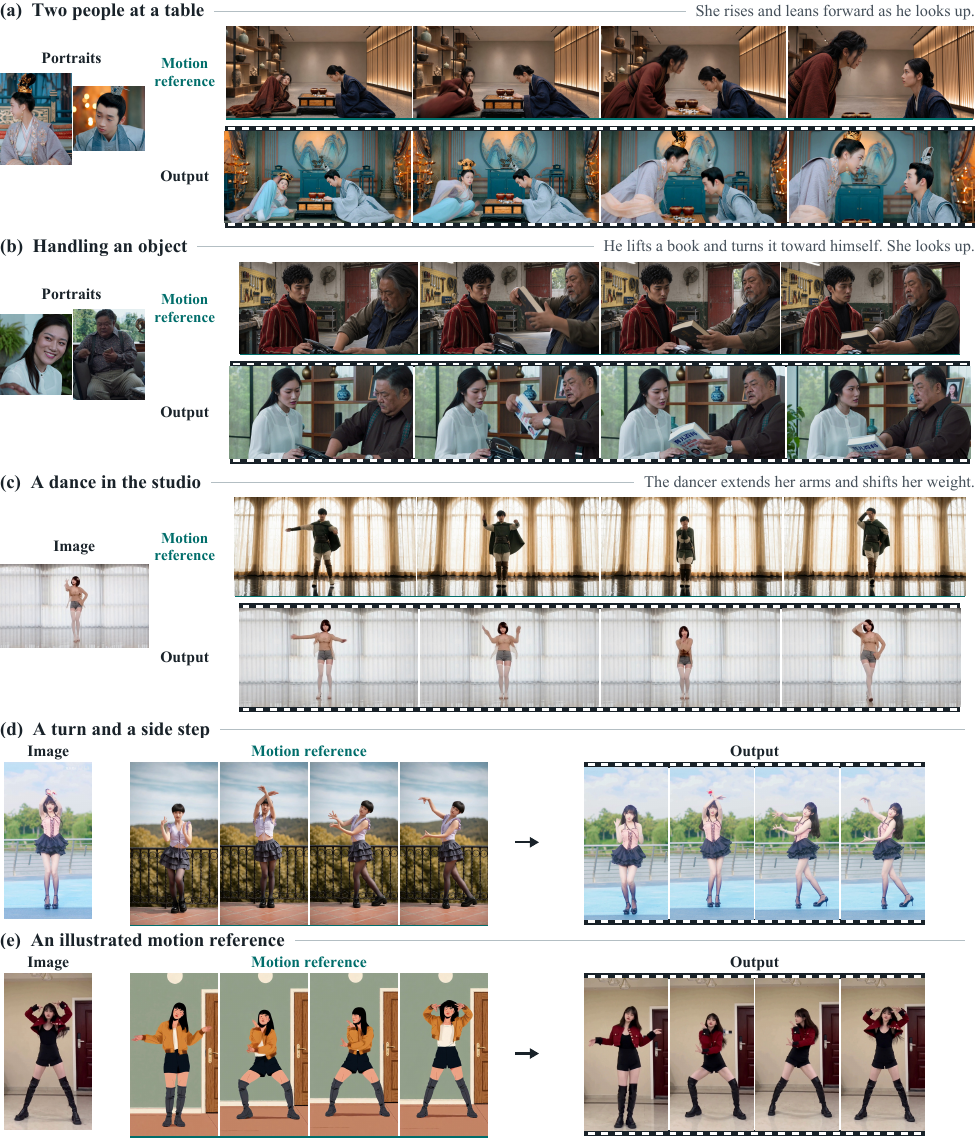}
\caption{\lead{Motion transfer from filmed and illustrated performances.} The images at left specify appearance. In (a) and (b), one motion video guides both characters. In (c), the dancer changes stance in a new setting. Panels (d) and (e) align reference and generated filmstrips side by side, with corresponding frames sampled at the same time. In (e), the dancer reproduces the illustrated figure's knee bend and raised hands.}
\label{fig:gallery-actions}
\end{figure}

\noindent Figures~\ref{fig:gallery-portraits}--\ref{fig:gallery-actions} expand on the reference combinations in Figure~\ref{fig:teaser}. Filmstrips show generated frames in chronological order. In Figures~\ref{fig:gallery-portraits} and~\ref{fig:gallery-motion}, gold marks words absent from the voice samples. Quotations translate the Mandarin dialogue. The listening supplement pairs the outputs in Figures~\ref{fig:gallery-portraits}d, \ref{fig:gallery-portraits}f, \ref{fig:gallery-motion}c and~\ref{fig:gallery-motion}d with their voice samples and those in Figures~\ref{fig:gallery-audio}--\ref{fig:gallery-multitrack} with their input tracks.

\begingroup
\definecolor{promptbar}{HTML}{5C6065}
\definecolor{prompttext}{HTML}{122C6B}
\definecolor{promptfield}{HTML}{021B55}
\newfontfamily\LHMono{lmmono10-regular.otf}[Ligatures=NoCommon]
\newfontfamily\LHHan{FandolSong-Regular.otf}
\newcommand{\LHfield}[1]{\par\addvspace{.43\baselineskip}{\color{promptfield}\fontsize{10.2}{10.9}\selectfont#1\strut\par}\nobreak}
\newcommand{\LHpara}{\par\addvspace{.23\baselineskip}}
\newcommand{\LHitem}{\par\addvspace{.11\baselineskip}}
\newenvironment{LHprompt}[4]{\begin{tcolorbox}[colback=white,colframe=promptbar,colbacktitle=promptbar,coltitle=white,coltext=prompttext,arc=2.2pt,boxrule=.65pt,boxsep=0pt,left=11pt,right=11pt,top=7pt,bottom=8pt,lefttitle=11pt,righttitle=11pt,toptitle=4.6pt,bottomtitle=4.6pt,before skip=0pt,after skip=5pt,fonttitle=\rmfamily\bfseries\fontsize{12}{14}\selectfont,title={\strut #1\hfill{\fontsize{10.4}{12}\selectfont #2}}]
\raggedright\LHMono\fontsize{#3}{#4}\selectfont\setlength{\parindent}{0pt}\setlength{\parskip}{0pt}\hyphenpenalty=10000\exhyphenpenalty=10000\relax
}{\par\end{tcolorbox}}

\clearpage
\section{H3 Prompts for Multi-Reference Generation}
\label{app:assembled-prompts}
Figures~\ref{fig:prompt-frames}--\ref{fig:prompt-tracks} show complete H3 prompts from Section~\ref{sec:prompt-assembly}. The field \texttt{subject\_definitions} assigns references, \texttt{retention\_analysis} identifies what to preserve, and \texttt{detailed\_description} orders actions and dialogue. In Figure~\ref{fig:prompt-voices}, \texttt{<Audio 1>} sets the voice of \texttt{<Subject 2>}, the first speaker. In Figure~\ref{fig:prompt-tracks}, it supplies the recorded speech and its timing.

\noindent\begin{minipage}{\linewidth}
\captionsetup{type=figure}
\captionsetup{skip=6pt}
\begin{LHprompt}{First and last frames}{R2VA}{9.4}{11.25}
\LHfield{subject\_definitions:}
<Picture~1> is the first frame of [Shot~1]. Both men sit by the orange tent against softly blurred snowy mountains, beginning with smiles.
\LHitem
<Picture~2> is the last frame of [Shot~1]. The men remain beside the tent, their expressions quieter, with the red tassel hanging beside the bearded man's face.
\LHfield{summary:}
[keyframe completion] Two men beside a tent look upward, their smiles settling into quieter expressions. <Picture~1> anchors the opening composition and <Picture~2> anchors the final frame.
\LHfield{retention\_analysis:}
<Picture~1> ([Shot~1] first frame): fully\_preserved - Preserve the opening composition.
\LHitem
<Picture~2> ([Shot~1] last frame): fully\_preserved - Preserve the closing composition.
\LHfield{detailed\_description:}
Warm, low-angle front-left sunlight gives the scene a cinematic warm palette and soft contrast.
\LHitem
[Shot~1] The shot opens on <Picture~1>. A static, eye-level medium two-shot captures two men outdoors against a softly blurred background of pale, snow-covered mountains under a hazy, light gray-blue sky. On the left, a clean-shaven East Asian man with chin-length, center-parted dark hair leans out from the opening of an orange tent dusted with frost on its upper left exterior. He wears a black quilted zip-up jacket over a grey patterned inner layer. Beside him on the right sits a man with a weathered, tanned complexion, dark beard, and mustache, wearing a bulky, cream-colored sheepskin coat with a thick fleece collar. He wears a coiled red fabric wrap over his dark hair, with a long red fringed tassel hanging down past his left shoulder, a green drop earring on his left ear, and a necklace of large turquoise, red, and dark beads. Warm, low-angle sunlight illuminates both men's faces from the front-left, creating soft highlights and gentle contrast in a cinematic, warm-toned palette.
\LHpara
At the start of the clip, both men look forward and slightly up toward the upper left with open-mouthed smiles. The man on the left releases an audible, breathy sigh of relief as his smile gradually softens; his mouth closes, his jaw relaxes, and he blinks slowly while maintaining his upward gaze in quiet contemplation. Simultaneously, the man on the right shifts his gaze slightly, his broad smile fading as his lips slowly come together and his brow furrows slightly into an attentive, solemn expression while the red fringes of his headwear sway gently in the breeze. Throughout the clip, a low, steady ambient wind blows softly in the background.
\LHpara
The shot ends on <Picture~2>. The men remain beside the tent, their expressions quieter, with the red tassel hanging beside the bearded man's face.
\LHfield{overall\_soundscape:}
Low, steady wind continues softly, with the left man's audible breathy sigh.
\LHfield{non\_diegetic\_music:}
N/A
\end{LHprompt}\par
\caption{\lead{Prompt for keyframe completion.} The prompt specifies the transition between the two reference frames, including the gradual change in both men's smiles and the timing of the sigh by the man on the left.}
\label{fig:prompt-frames}
\end{minipage}\par
\clearpage
\noindent\begin{minipage}{\linewidth}
\captionsetup{type=figure}
\captionsetup{skip=6pt}
\begin{LHprompt}{Independent pose control for two people}{Pose-RV}{9.4}{11.46}
\LHfield{subject\_definitions:}
<Subject~1> is the older man with a braided queue, mustache, goatee, and blue-gray high-collared robe. Use <Picture~1> for appearance and <Video~1> for body posture and movement.
\LHitem
<Subject~2> is the man with a braided queue in a textured dark gray garment with rolled sleeves and a dark sash. Use <Picture~2> for appearance and <Video~2> for body posture and movement.
\LHitem
<Subject~3> refers to the woodland clearing with leaf-strewn ground and green foliage. Use <Picture~3> as the appearance reference.
\LHfield{summary:}
[reference generation] In <Subject~3>, <Subject~2> offers a knotted cloth bundle and <Subject~1> takes it while holding a stack of envelopes. Body posture and movement follow <Video~1> for <Subject~1> and <Video~2> for <Subject~2>.
\LHfield{retention\_analysis:}
<Subject~1>: fully\_preserved - In [Shot~1], retain the appearance of the older man with a braided queue, mustache, goatee, and blue-gray high-collared robe, using <Picture~1> as the visual reference. Follow <Video~1> for holding the envelopes in his right hand and taking the cloth bundle with his left.
\LHitem
<Subject~2>: fully\_preserved - In [Shot~1], retain the appearance of the man with a braided queue in a textured dark gray garment with rolled sleeves and a dark sash, using <Picture~2> as the visual reference. Follow <Video~2> for extending the knotted bundle in his right hand.
\LHitem
<Subject~3>: fully\_preserved - In [Shot~1], retain the woodland clearing with leaf-strewn ground and green foliage using <Picture~3> as the visual reference.
\LHfield{detailed\_description:}
[Shot~1] An eye-level medium shot captures two men in traditional Qing dynasty attire standing face-to-face in a woodland clearing, <Subject~3>, with leaf-strewn ground and green foliage. Both have shaved foreheads and braided queues. <Subject~1>, the older man on the left, has a mustache and goatee, wearing a blue-gray high-collared robe with dark trim, and holds a stack of yellowish paper envelopes in his right hand. <Subject~2>, the younger man on the right, wears a textured dark gray garment with rolled sleeves and a dark sash.
\LHpara
Initially, the younger man extends a knotted dark gray cloth bundle in his right hand toward the older man while breathing heavily with a slightly open mouth and furrowed brow, producing a distinct audible exhale. The older man reaches out his left hand to take the bundle by its knot. Once handed over, the younger man lowers his arm to his side and watches closely, tilting his head slightly downward as his mouth closes. Meanwhile, the older man shifts his gaze down to the bundle, brings his right hand up to untie the knot, and slips the stack of envelopes into the opening of the cloth bag, accompanied by crisp rustling sounds. Throughout the interaction, the camera subtly tracks to the right, revealing part of a traditional pavilion on the far right edge of the frame. Soft, somber background music featuring sustained strings and gentle piano notes plays continuously beneath the ambient sounds.
\LHfield{overall\_soundscape:}
Crisp rustling accompanies the handling of the envelopes and cloth bag.
\LHfield{non\_diegetic\_music:}
Soft somber strings and gentle piano.
\end{LHprompt}\par
\caption{\lead{Independent pose references for a coordinated handover.} \texttt{<Video 2>} specifies the younger man's right-hand movement as he offers the bundle. \texttt{<Video 1>} specifies the older man's left-hand movement as he accepts it. The third image provides the setting.}
\label{fig:prompt-pose}
\end{minipage}\par
\clearpage
\noindent\begin{minipage}{\linewidth}
\captionsetup{type=figure}
\captionsetup{skip=6pt}
\begin{LHprompt}{Two portraits and two voice samples}{RA2VA}{9.25}{10.95}
\LHfield{subject\_definitions:}
<Subject~1> is the taller man in <Picture~1>, with short dark hair graying at the temples, a trimmed salt-and-pepper beard, and a black long-sleeved zip-up shirt with the collar slightly open.
\LHitem
<Subject~2> is the woman in <Picture~2>, with long dark wavy hair, warm brown skin, a thin gold necklace, small stud earrings, and a black sleeveless top.
\LHitem
<Audio~1> is the voice-timbre reference for <Subject~2> (S1).
\LHitem
<Audio~2> is the voice-timbre reference for <Subject~1> (S2).
\LHfield{summary:}
[reference generation + audio reference] In a dimly lit medium close-up with a subtle slow push-in, <Subject~2> and <Subject~1> stare ahead in disbelief and exchange brief English lines before turning to lock eyes. <Subject~2>'s voice timbre is guided by <Audio~1>, and <Subject~1>'s voice timbre is guided by <Audio~2>.
\LHfield{retention\_analysis:}
<Subject~1> (appears in [Shot~1]): fully\_preserved - his facial features, salt-and-pepper beard, graying temples, and black zip-up shirt from <Picture~1> are fully maintained.
\LHitem
<Subject~2> (appears in [Shot~1]): fully\_preserved - her facial features, long dark wavy hair, gold necklace, earrings, and black sleeveless top from <Picture~2> are fully maintained.
\LHitem
<Audio~1>: reference - its vocal timbre guides the dialogue delivery of <Subject~2> without copying the original signal.
\LHitem
<Audio~2>: reference - its vocal timbre guides the dialogue delivery of <Subject~1> without copying the original signal.
\LHfield{detailed\_description:}
The video is shot in a glossy, suspenseful cinematic style inside a dimly lit room, contrasting cool blue-gray key light on the left sides of the faces with a warm amber background glow and a shallow depth of field.
\LHitem
[Shot~1] A nearly stationary medium close-up with a subtle, slow push-in frames <Subject~2> on the left and taller <Subject~1> on the right standing side by side, both initially staring forward toward the camera in disbelief. Behind them, a softly out-of-focus recessed rectangular wall niche is illuminated by warm hidden lighting, showcasing five vertical golden-brown textured art panels. At the beginning of the clip, <Subject~2>'s eyebrows are drawn together and her mouth opens slightly as <Subject~2> (S1) asks in a breathy, stunned, medium-pitched voice using the voice timbre referenced from <Audio~1>, <d>[English] What?</d> Her jaw remains slightly slack as she continues staring ahead. Beside her, <Subject~1> keeps his brow furrowed and eyes fixed forward, and <Subject~1> (S2) replies in a low, gravelly, subdued voice with minimal lip movement guided by <Audio~2>, <d>[English] Right out from under us.</d> After finishing around 00:02, he presses his lips together, swallows subtly, and maintains his forward gaze for a beat while <Subject~2>'s mouth remains slightly parted. Around 00:03, <Subject~2> slowly turns her head to her left and tilts her chin up to look directly at <Subject~1>'s face, her expression remaining tense and questioning. A moment later, <Subject~1> turns his head to his right and lowers his gaze to meet hers, keeping his jaw set and brow furrowed as they lock eyes through the end of the clip.
\LHfield{overall\_soundscape:}
Quiet interior room ambience.
\LHfield{non\_diegetic\_music:}
A suspenseful orchestral score featuring sustained, high-pitched, trembling strings and a low, ominous drone builds steadily in volume and intensity, swelling dramatically as the two turn to look at one another.
\end{LHprompt}\par
\caption{\lead{Separate indexing of speakers and visible subjects.} The woman in \texttt{<Picture 2>} speaks first as S1 in the voice specified by \texttt{<Audio 1>}. The man in \texttt{<Picture 1>} responds as S2 in the voice specified by \texttt{<Audio 2>}. The script provides both utterances.}
\label{fig:prompt-voices}
\end{minipage}\par
\clearpage
\noindent\begin{minipage}{\linewidth}
\captionsetup{type=figure}
\captionsetup{skip=6pt}
\renewcommand{\LHMono}{\fontspec{lmmono10-regular.otf}[FakeStretch=.90,Ligatures=NoCommon]}
\begin{LHprompt}{Shared motion video with separate audio tracks}{RVA2VA}{8.9}{10.0}
\LHfield{subject\_definitions:}
<Subject~1> is the young East Asian woman whose appearance comes from <Picture~1> and whose actions, expressions, and performance come from <Video~1>.
\LHitem
<Subject~2> is the young East Asian man whose appearance comes from <Picture~2> and whose actions, expressions, and performance come from <Video~1>.
\LHitem
<Video~1> is the reference video providing the background environment, composition, camera movement, and performance timeline.
\LHitem
<Audio~1> is the reused speech stem track for <Subject~1> (S1).
\LHitem
<Audio~2> is the ambience and sound-effects stem track reused in the target video.
\LHfield{summary:}
[reference generation + audio reuse] The target video captures <Subject~1> and <Subject~2> in the quiet indoor setting from <Video~1>, following the background environment, static eye-level medium close-up, and performance timeline of <Video~1>. <Subject~1> delivers her somber line via <Audio~1> while <Subject~2> watches motionless, and the room tone, muffled thud, and faint distant crying are reused from <Audio~2>.
\LHfield{retention\_analysis:}
<Subject~1> (appears in [Shot~1]): fully\_preserved - the woman's tied-back dark hair with loose strands, muted blue collared outer garment over a white crew-neck top, and small shiny left earring from <Picture~1> are retained alongside her performance from <Video~1>.
\LHitem
<Subject~2> (appears in [Shot~1]): fully\_preserved - the man's short dark hair and dark knit sweater with beige and dark vertical striped shoulder detailing from <Picture~2> are retained alongside his performance from <Video~1>.
\LHitem
<Video~1> (background environment, composition, camera movement, and performance timeline): fully\_preserved - the floral-wallpapered indoor room, static eye-level medium close-up, shallow depth of field, and subdued performance timeline are preserved.
\LHitem
<Audio~1>: partially\_copy - <Audio~1> is copied as the target video's speech layer for <Subject~1> while other layers remain separate.
\LHitem
<Audio~2>: partially\_copy - <Audio~2> is copied as the target video's ambience and sound-effects layer while other layers remain separate.
\LHfield{detailed\_description:}
The target video uses soft, diffused indoor lighting from the front-left, creating gentle shadows and a quiet, somber atmosphere with a warm, desaturated color palette.
\LHitem
[Shot~1] Following the static, eye-level medium close-up and indoor background environment of <Video~1>, <Subject~1>, the young East Asian woman from <Picture~1> in sharp focus at the center wearing a muted blue collared outer garment over a white crew-neck top, a small shiny earring on her left earlobe, and dark hair tied back with loose strands framing the right side of her face, sits before a dark green floral-and-vine wallpapered wall, a curved yellow-brown wooden headboard at the lower left, and a warm beige wall on the right. Slightly out of focus in the right foreground in partial left profile is <Subject~2>, the young East Asian man from <Picture~2> with short dark hair and a dark knit sweater with beige and dark vertical striped detailing on the right shoulder. At the beginning, the reused ambience and sound-effects stem <Audio~2> introduces a brief, low-pitched muffled thud against a quiet room tone. <Subject~1> holds her head slightly tilted left, gazing downward toward the lower left with lowered eyelids, softly furrowed brows, and closed lips in a downcast expression while <Subject~2> remains motionless facing her. Around 00:01, she raises her eyelids slightly while keeping her gaze fixed downward and to her right. Near 00:03, a faint, distant crying or wailing sound is briefly audible via <Audio~2>. Near 00:04, <Subject~1> blinks slowly and parts her lips slightly, then speaks softly via the reused speech stem <Audio~1> in a low, gentle, slightly breathy Mandarin voice at a slow pace, <d>[Mandarin] {\LHHan 我想见见他。}</d> her lower jaw moving subtly while her gaze stays downward to the left. Afterward, her lips remain slightly parted and solemn as <Subject~2> continues watching her without moving until the clip ends.
\LHfield{overall\_soundscape:}
Quiet indoor room tone, a brief low-pitched muffled thud at the start, and a faint distant crying sound around 00:03 are reused from <Audio~2>.
\LHfield{non\_diegetic\_music:}
N/A
\end{LHprompt}\par
\caption{\lead{Shared motion reference with separate audio tracks.} Both characters follow \texttt{<Video 1>}. The recording in \texttt{<Audio 1>} specifies the woman's original Mandarin speech and its timing. The effects track in \texttt{<Audio 2>} contains the thud and distant crying.}
\label{fig:prompt-tracks}
\end{minipage}\par
\endgroup
\end{document}